\documentclass[english,a4paper,12pt]{article}

\usepackage{amsxtra, amsfonts, amssymb, amstext, amsmath, mathtools}
\usepackage{amsthm}
\usepackage{booktabs}
\usepackage{nicefrac}
\usepackage{xspace}
\usepackage{url}
\usepackage{graphics,color}
\usepackage[algo2e,ruled,vlined,linesnumbered]{algorithm2e}\SetArgSty{upshape}
\usepackage{algcompatible}
\usepackage{algorithm}
\usepackage{wrapfig}
\usepackage{lmodern}
\usepackage{natbib}
\usepackage{amsmath}
\usepackage{hyperref}

\newtheorem{theorem}{Theorem}
\newtheorem{lemma}[theorem]{Lemma}

\newtheorem{definition}[theorem]{Definition}
\usepackage{amsthm}

\newcommand{\NSGA}{\mbox{NSGA-II}\xspace}

\newcommand{\OMM}{\textsc{OneMinMax}\xspace}

\newcommand{\threeoneminmax}{\textsc{3-OneMinMax}\xspace}

\DeclareMathOperator{\cDis}{cDis}

\newcommand{\eps}{\varepsilon}

\begin{document}
\sloppy

\title{The NSGA-II Struggles to Approximate Pareto Fronts Beyond Two Objectives}
\author{
Jialin Tu\textsuperscript{1},
Weijie Zheng\textsuperscript{1,2}\thanks{Corresponding author.},
Benjamin Doerr\textsuperscript{3}
\\[0.7em]
\parbox{0.97\textwidth}{\centering\small \textsuperscript{1}School of Computer Science and Technology, State Key Laboratory of Smart Farm Technologies and Systems, International Research Institute for Artificial Intelligence, Harbin Institute of Technology, Shenzhen, China\\
\textsuperscript{2}Pengcheng Laboratory, Shenzhen, China\\
\textsuperscript{3}Laboratoire d'Informatique (LIX), CNRS, \'Ecole Polytechnique, Institut Polytechnique de Paris, Palaiseau, France\\
tujialin@stu.hit.edu.cn, zhengweijie@hit.edu.cn, doerr@lix.polytechnique.fr}
}
\date{}
\maketitle

\begin{abstract}
The non-dominated sorting genetic algorithm II (NSGA-II) is one of the most widely used multi-objective evolutionary algorithms (MOEAs). Recent theoretical studies have revealed its difficulties in covering entire Pareto fronts beyond two objectives. However, these results do not necessarily imply difficulties in obtaining good approximations, a task arguably more relevant in practice. Existing theoretical studies of the approximation ability of popular MOEAs have so far focused on bi-objective problems.

On simple versions of the \textsc{OneMinMax} benchmark with three or more objectives, we show that these difficulties persist even when only a good approximation is sought. For a wide range of population sizes and irrespective of the combined parent and offspring population, both the original and the sequential survival selection of the NSGA-II produce, with high probability, a population whose additive approximation error is asymptotically larger than the optimal error attainable with the same population size. Even when the population size is an arbitrarily large constant multiple of the Pareto front size, the resulting additive approximation error exceeds any fixed constant with high probability.

On the positive side, we establish an approximation guarantee for the NSGA-II using the truthful crowding distance in a specific setting. 

\end{abstract}

\section{Introduction}

Recent years have witnessed substantial progress in the theoretical understanding of popular multi-objective evolutionary algorithms (MOEAs), particularly the non-dominated sorting genetic algorithm II (NSGA-II) proposed by Deb et al.~\cite{DebPAM02}. Mathematical runtime analyses~\cite{ZhengLD22,DoerrQ22ppsn,BianQ22,DangOSS23aaai,DoerrQ23tec,DoerrQ23crossover,ZhengD23aij} have demonstrated the efficiency of the NSGA-II in computing the entire Pareto fronts of several classic bi-objective benchmark problems. For larger numbers of objectives, however, the situation changes drastically. Zheng and Doerr~\cite{ZhengD24many} showed that, already on simple versions of the \textsc{OneMinMax} benchmark with three or more objectives, even when the population size is an arbitrarily large constant multiple of the size of the Pareto front, a constant fraction of the Pareto front remains uncovered throughout an exponential number of generations with high probability. More recently, Doerr, Korkotashvili, and Krejca~\cite{DoerrKK25} also established an exponential runtime lower bound for the NSGA-II on the many-objective LOTZ benchmark.

In practical applications, however, computing the entire Pareto front may be infeasible or even undesirable, particularly when the number of objectives is large. Instead, obtaining a good approximation of the Pareto front within a reasonable amount of time is often more important. From this perspective, the above negative results do not necessarily imply that the NSGA-II has difficulties in approximating Pareto fronts. Indeed, even a population missing a constant fraction of the Pareto front may still provide a good approximation if the objective vectors represented in the population are well distributed across the Pareto front. It is therefore natural to ask whether the difficulties of the NSGA-II in covering Pareto fronts beyond two objectives extend to approximating them.

The practical relevance of approximating Pareto fronts has recently motivated a growing body of theoretical research on the approximation ability of popular MOEAs. For the NSGA-II, Zheng and Doerr~\cite{ZhengD22gecco,ZhengD25approx} revealed potential difficulties of its original survival selection in preserving good approximations and established approximation guarantees for two variants of the algorithm. Subsequent studies established approximation guarantees for several other popular MOEAs, including the NSGA-III~\cite{DengZD25}, the SMS-EMOA~\cite{LiZZD25}, the SPEA2~\cite{AlghouassDKL25,LiZZD25}, and the MOEA/D~\cite{TuZD27}. To the best of our knowledge, however, these theoretical studies have so far been restricted to bi-objective optimization problems (see Section~\ref{sec:previous-work} for a detailed review). Although several empirical studies~\cite{BringmannFNW11,WagnerBFN15,IshibuchiMMN20} have observed difficulties of the NSGA-II in approximating Pareto fronts for larger numbers of objectives, a rigorous mathematical understanding of these difficulties is still lacking.

\paragraph{Our Contributions.}
In this work, we conduct the first theoretical analysis of the approximation ability of the NSGA-II beyond two objectives. We show that, already on simple versions of the \textsc{OneMinMax} benchmark with three or more objectives, the difficulties of the NSGA-II persist even when only a good approximation of the Pareto front is desired.

To quantify these difficulties, we adopt the commonly used notion of additive $\varepsilon$-approximation~\cite{HorobaN09} and compare the additive approximation error of the populations obtained by the NSGA-II with the smallest possible error attainable with the same population size. To this end, we first derive the exact optimal additive approximation error $\varepsilon_{\mathrm{opt}}(N)$ achievable with a population of size $N$ for a class of multi-objective optimization problems sharing the same Pareto front as the $m$-objective \textsc{OneMinMax} benchmark with an even number of objectives (Theorem~\ref{theo:optimal-eps}).

For the $m$-objective \textsc{OneMinMax} benchmark with an even constant $m\geq 4$, we show that the approximation difficulties of the NSGA-II arise from its survival selection mechanism, irrespective of whether the original or the sequential survival selection is employed. For a population size $N=\omega(n)$ satisfying $N<|F^*|$, where $n$ denotes the problem size and $F^*$ denotes the Pareto front, we prove that, irrespective of the combined parent and offspring population, the population $P$ obtained after survival selection satisfies
\[
    \frac{\varepsilon(P)}{\varepsilon_{\mathrm{opt}}(N)} = \omega(1)
\]
with high probability (Theorem~\ref{theo:m-bad-approximation}). That is, the additive approximation error $\varepsilon(P)$ is asymptotically larger than the optimal approximation error attainable with the same population size, even on one of the simplest benchmarks for optimization with more than two objectives. Moreover, for any constant $a\geq 1$ and population size $|F^*|\leq N\leq a|F^*|$, Theorem~\ref{theo:m-bad-approximation} shows that
\[
    \varepsilon(P) = \Omega\big((\ln n)^{2/m}\big)
\]
with high probability. Hence, even when the population size is an arbitrarily large constant multiple of the size of the Pareto front, the NSGA-II fails to obtain a population with a constant additive approximation error through its survival selection. This result provides a finer characterization of the difficulties of the NSGA-II than the previous result of Zheng and Doerr~\cite{ZhengD24many}, which showed that a constant fraction of the Pareto front remains uncovered.

To investigate how early these approximation difficulties arise as the number of objectives increases, we further consider the three-objective \textsc{OneMinMax} benchmark. For any constant $a\geq 1$ and population size $4n+7\leq N\leq a|F^*|$, we prove that
\[
    \varepsilon(P) = \Omega\left(\min\left\{\sqrt{n},\sqrt{\frac{|F^*|\ln |F^*|}{N}}\right\}\right)
\]
with high probability (Theorem~\ref{theo:three-omm-bad-approximation}), again irrespective of the combined parent and offspring population and for both survival selection mechanisms. In particular, for population sizes satisfying $|F^*|\leq N\leq a|F^*|$, we obtain $\varepsilon(P)=\Omega(\sqrt{\ln n})$ with high probability. These results show that the approximation difficulties of the NSGA-II emerge already with three objectives and, unlike in the bi-objective case, cannot generally be overcome by updating the crowding distance after each removal.

Finally, we investigate whether these approximation difficulties can be overcome by changing the way the crowding distance is computed. We show that this is indeed possible in a specific setting using the truthful crowding distance proposed in~\cite{ZhengGD26}. More precisely, we consider the sequential NSGA-II-T with fair parent selection and standard bitwise mutation optimizing the $m$-\OMM benchmark for any even constant $m\geq 4$. For any constant $0<\delta<m/2-1$ and population size $N=|F^*|-k$ satisfying $1\leq k\leq |F^*|/n^{1+\delta}$, we prove that, starting from an arbitrary initial population, the algorithm reaches a population with an additive approximation error of $O(1)$ within $O(n\log n)$ generations and maintains an error of $O(1)$ for any fixed polynomial number of subsequent generations, with high probability (Theorem~\ref{theo:NSGA-II-T-approximation}). Since $\eps_{\mathrm{opt}}(N)=\Theta(1)$ for these population sizes from Theorem~\ref{theo:optimal-eps}, the bound on the additive approximation error is asymptotically tight. 

\section{Preliminaries and Related Work}

In this section, we first introduce the basic notions of multi-objective optimization and the approximation measure used in this work. We then present the \textsc{OneMinMax} benchmark and describe the NSGA-II with its two survival selection mechanisms considered in this work. Finally, we review existing theoretical results on the approximation ability of popular MOEAs.

Throughout this paper, we use $\mathbb{N}$ and $\mathbb{N}^*$ to denote the sets of non-negative and positive integers, respectively.
For any two integers $a$ and $b$ with $a\leq b$, we write $[a..b]:=\{a,a+1,\ldots,b\}$ and abbreviate $[1..b]$ by $[b]$ for $b\in\mathbb{N}^*$.
For a bit string $x\in\{0,1\}^n$, we denote by $|x|_0$ and $|x|_1$ the numbers of zeros and ones in $x$, respectively.

\subsection{Multi-Objective Optimization and Additive $\varepsilon$-Approximation}

We consider pseudo-Boolean multi-objective optimization problems, that is, the maximization of $f=(f_1,\ldots,f_m):\{0,1\}^n\to\mathbb{R}^m$, where $n$ is the problem size and $m\geq 2$ is the number of objectives.

For two solutions $x,y\in\{0,1\}^n$, we say that $x$ \emph{weakly dominates} $y$, denoted by $x\succeq y$, if $f_i(x)\geq f_i(y)$ for all $i\in[m]$. We say that $x$ \emph{dominates} $y$, denoted by $x\succ y$, if $x\succeq y$ and $f(x)\neq f(y)$. A solution $x$ is called \emph{Pareto optimal} if there exists no solution $y$ such that $y\succ x$. The set of all Pareto-optimal solutions is called the \emph{Pareto set} and is denoted by
\[
    S^*:=\{x\in\{0,1\}^n\mid \nexists\,y\in\{0,1\}^n: y\succ x\}.
\]
The corresponding set of objective vectors is called the \emph{Pareto front} and is denoted by
\[
    F^*:=\{f(x)\mid x\in S^*\}.
\]

Following Laumanns et al.~\cite{LaumannsTDZ02}, for $\varepsilon\geq 0$, we call a set of objective vectors $U$ \emph{an additive $\varepsilon$-approximation} of the Pareto front if, for every $v\in F^*$, there exists a vector $u\in U$ such that $u_i+\varepsilon\geq v_i$ for all $i\in[m]$. By a slight abuse of terminology, we also call a population $P$ (a multiset of solutions) an additive $\varepsilon$-approximation of the Pareto front if its set of objective vectors $f(P):=\{f(x)\mid x\in P\}$ satisfies the above condition.

To quantify the approximation quality of a nonempty population $P$, we define its \emph{additive approximation error} $\varepsilon(P)$ as the smallest $\varepsilon\geq 0$ for which $P$ is an additive $\varepsilon$-approximation of the Pareto front. This quantity coincides with the additive $\varepsilon$-indicator~\cite{ZitzlerEtAl03} of $f(P)$ with the Pareto front $F^*$ as the reference set. The following lemma gives an equivalent characterization of $\varepsilon(P)$, which is more convenient for our analysis.

\begin{lemma}
\label{lem:approximation-error}
    For any nonempty population $P$, we have
    \[
        \varepsilon(P)=\max_{v\in F^*}\min_{x\in P}\max_{i\in[m]}\{v_i-f_i(x)\}.
    \]
    Moreover, $\varepsilon(P)=0$ if and only if $P$ covers the entire Pareto front.
\end{lemma}

\begin{proof}
For any $\varepsilon\geq 0$, by the definition of an additive $\varepsilon$-approximation, $P$ is an additive $\varepsilon$-approximation of the Pareto front if and only if, for every $v\in F^*$, there exists an individual $x\in P$ such that $v_i-f_i(x)\leq\varepsilon$ for all $i\in[m]$. This is equivalent to
\[
    \max_{v\in F^*}\min_{x\in P}\max_{i\in[m]}\{v_i-f_i(x)\}\leq\varepsilon.
\]
Since no Pareto-optimal objective vector is dominated by the objective vector of any feasible solution, we have $\max_{i\in[m]}\{v_i-f_i(x)\}\geq 0$ for all $v\in F^*$ and $x\in P$. Hence, the smallest $\varepsilon\geq 0$ satisfying the above inequality is $\max_{v\in F^*}\min_{x\in P}\max_{i\in[m]}\{v_i-f_i(x)\}$.

Finally, by the definition of $\varepsilon(P)$, we have $\varepsilon(P)=0$ if and only if, for every $v\in F^*$, there exists an individual $x\in P$ such that $f_i(x)\geq v_i$ for all $i\in[m]$. By the Pareto optimality of $v$, this is equivalent to $f(x)=v$, that is, $P$ covers the entire Pareto front.
\end{proof}

To assess the approximation ability of a multi-objective evolutionary algorithm, it is natural to compare the additive approximation error of the population obtained by the algorithm with the smallest attainable error for the same population size. Since duplicate individuals do not affect the additive approximation error, the smallest possible error for a population of size $N$ can be determined by considering nonempty sets of at most $N$ solutions. This motivates the following definition.

\begin{definition}
\label{def:optimal-eps}
    Let $N\in\mathbb{N}^*$. The optimal additive approximation error for a population size $N$ is defined as
    \[
        \eps_{\mathrm{opt}}(N):=
        \min_{\substack{P\subseteq\{0,1\}^n\\1\leq |P|\leq N}}
        \eps(P).
    \]
\end{definition}

The following lemma shows that, when determining $\eps_{\mathrm{opt}}(N)$, we can further restrict our attention to populations consisting only of Pareto-optimal solutions.

\begin{lemma}
\label{lem:pareto-optimal-less-eps}
    Consider an $m$-objective maximization problem $f$ over a finite search space. For any nonempty population $P$, there exists a population $P'$ consisting only of Pareto-optimal solutions such that $|P'|\leq |P|$ and $\varepsilon(P')\leq\varepsilon(P)$.
\end{lemma}

\begin{proof}
Since the search space is finite, for each $x\in P$, there exists a Pareto-optimal solution $y_x$ such that $y_x\succeq x$. Let $P'=\{y_x\mid x\in P\}$. Clearly, $|P'|\leq |P|$. Since $f_i(y_x)\geq f_i(x)$ for all $i\in[m]$, we have
\begin{equation*}
    \begin{split}
        \varepsilon(P')
        &=\max_{v\in F^*}\min_{x\in P}
        \max_{i\in[m]}\{v_i-f_i(y_x)\}
        \leq\max_{v\in F^*}\min_{x\in P}
        \max_{i\in[m]}\{v_i-f_i(x)\}
        =\varepsilon(P).\qedhere
    \end{split}
\end{equation*}
\end{proof}

\subsection{The $m$-Objective \textsc{OneMinMax} Benchmark}

As in several previous theoretical studies on the approximation ability of popular MOEAs~\cite{ZhengD22gecco,ZhengD25approx,DengZD25,AlghouassDKL25}, we consider the \textsc{OneMinMax} benchmark. More precisely, we consider its versions with three or more objectives, which allow us to directly relate our results to the previously established difficulties of the NSGA-II in covering entire Pareto fronts~\cite{ZhengD24many}. We first introduce the version with an even number of objectives.

\begin{definition}
\textup{\cite[Definition~1]{ZhengD24many}}
    Let $m\geq 2$ be an even integer and let $n$ be a positive integer divisible by $m/2$. The $m$-objective \textsc{OneMinMax} benchmark is the function $f:\{0,1\}^n\to\mathbb{R}^m$ defined by
    \begin{equation*}
        \begin{aligned}
            f_{2i-1}(x)&=\sum_{j=(i-1)\frac{2n}{m}+1}^{i\frac{2n}{m}}(1-x_j),\\
            f_{2i}(x)&=\sum_{j=(i-1)\frac{2n}{m}+1}^{i\frac{2n}{m}}x_j,
        \end{aligned}
        \qquad i\in[m/2].
    \end{equation*}
\end{definition}

For $m=2$, this benchmark reduces to the original bi-objective \textsc{OneMinMax} benchmark. Since the sum of the objective values of every search point is $n$, every search point is Pareto optimal. The Pareto front is thus
\[
    F^*=\left\{\left(\frac{2n}{m}-a_1,a_1,\ldots,\frac{2n}{m}-a_{m/2},a_{m/2}\right)\;\middle|\;a_i\in[0..2n/m],\ i\in[m/2]\right\}.
\]
Consequently, the size of the Pareto front is $|F^*|=(2n/m+1)^{m/2}$.

For our analysis of the NSGA-II-T, we use the following notion of neighboring objective vectors.

\begin{definition}
\textup{\cite[Definition~6]{ZhengD24many}}
\label{def:neighbors}
    Two objective vectors $u,v\in F^*$ are called \emph{neighbors} if $\sum_{j=1}^{m/2}|u_{2j}-v_{2j}|=1$.
\end{definition}

Each neighbor of an objective vector $v\in F^*$ is obtained by increasing or decreasing exactly one of its even-indexed coordinates by one and adjusting the corresponding odd-indexed coordinate accordingly. Hence, each objective vector $v\in F^*$ has at most $m$ neighbors and exactly $m$ neighbors if $0<v_{2j}<2n/m$ for all $j\in[m/2]$.

The above definition requires an even number of objectives. Zheng and Doerr~\cite{ZhengD24many} showed that the NSGA-II already encounters substantial difficulties in covering the entire Pareto front on the following three-objective version of \textsc{OneMinMax}, which we also consider in this work.

\begin{definition}
\textup{\cite[Definition~8]{ZhengD24many}}
    Let $n\geq 2$ be an even integer. The three-objective \textsc{OneMinMax} benchmark is the function $f:\{0,1\}^n\to\mathbb{R}^3$ defined by
    \begin{equation*}
        \begin{aligned}
            f_1(x)&=\sum_{i=1}^n(1-x_i),\\
            f_2(x)&=\sum_{i=1}^{n/2}x_i,\\
            f_3(x)&=\sum_{i=n/2+1}^n x_i.
        \end{aligned}
    \end{equation*}
\end{definition}

As in the version with an even number of objectives, the sum of the objective values of every search point is $n$, and hence every search point is Pareto optimal. The Pareto front is
\[
    F^*=\{(n-a-b,a,b)\mid a,b\in[0..n/2]\},
\]
and its size is $|F^*|=(n/2+1)^2$.

Two fundamental tasks in multi-objective optimization are to converge towards the Pareto front and to obtain a good spread of solutions across it. Since every search point is Pareto optimal on both versions of the \textsc{OneMinMax} benchmark, we can focus on how well the NSGA-II distributes its population across the Pareto front without having to account for the difficulties arising from convergence towards it. Moreover, since non-dominated sorting cannot distinguish between individuals on these benchmarks, they are particularly suitable for investigating the role of the crowding distance in the approximation ability of the NSGA-II.

\subsection{The NSGA-II}
\label{sec:nsga-ii}

The non-dominated sorting genetic algorithm II (NSGA-II)~\cite{DebPAM02} maintains a population of fixed size $N$. An individual is a solution in the search space, and a population is a multiset of individuals.

Starting from an initial population $P_0$ of size $N$, the NSGA-II proceeds in generations. In each generation $t\geq 0$, an offspring population $Q_t$ of size $N$ is generated from the parent population $P_t$ via parent selection and variation operators. The next parent population $P_{t+1}$ is then obtained by selecting $N$ individuals from the combined parent and offspring population $R_t=P_t\cup Q_t$ (where multiplicities are added). This process of selecting the next parent population is called \emph{survival selection}.

For survival selection, the NSGA-II first partitions $R_t$ into successive non-dominated fronts $F_1,F_2,\ldots$ via non-dominated sorting, where $F_i$ consists of all non-dominated individuals in $R_t\setminus\bigcup_{j<i}F_j$. Let $i^*=\min\{i\geq 1\mid\sum_{j=1}^{i}|F_j|\geq N\}$. All individuals in $F_1,\ldots,F_{i^*-1}$ are included in $P_{t+1}$. The remaining $N-\sum_{j<i^*}|F_j|$ individuals are selected from the \emph{critical front} $F_{i^*}$ based on their crowding distances, with preference given to individuals with larger crowding distances.

In this work, we consider both the original survival
selection~\cite{DebPAM02} and the sequential survival
selection proposed by Kukkonen and Deb~\cite{KukkonenD06}.
The two differ in whether the crowding distances are
updated after each removal of an individual from the
critical front.
For both survival selection strategies, ties in crowding
distance are broken uniformly at random.
Algorithm~\ref{alg:NSGA-II} gives the general framework
of the NSGA-II with both survival selection strategies.
We consider two different crowding distances, namely
the original crowding distance~\cite{DebPAM02} and the
recently proposed truthful crowding distance~\cite{ZhengGD26}.

\begin{algorithm}[!t]
\caption{The general framework of the NSGA-II}
\label{alg:NSGA-II}
\begin{algorithmic}[1]
\REQUIRE Population size $N$
\STATE Initialize $P_0$ with $N$ individuals sampled independently
       and uniformly at random from $\{0,1\}^n$
\FOR{$t=0,1,2,\ldots$}
    \STATE Generate an offspring population $Q_t$ of size $N$ from $P_t$
    \STATE $R_t\gets P_t\cup Q_t$
    \STATE $(F_1,F_2,\ldots)\gets
           \textsc{FastNonDominatedSort}(R_t)$
    \STATE $i^*\gets\min\{i\geq 1\mid
           \sum_{j=1}^{i}|F_j|\geq N\}$
    \STATE $k\gets N-\sum_{j<i^*}|F_j|$
    \STATE Compute the crowding distances in $F_{i^*}$
           via Algorithm~\ref{alg:CD} or~\ref{alg:tCD}
    \WHILE{$|F_{i^*}|>k$}
        \STATE Remove an individual with minimum crowding
               distance from $F_{i^*}$
        \IF{sequential survival selection}
            \STATE Update the crowding distances of all
                   affected individuals in $F_{i^*}$
        \ENDIF
    \ENDWHILE
    \STATE $P_{t+1}\gets\biguplus_{j=1}^{i^*}F_j$
\ENDFOR
\end{algorithmic}
\end{algorithm}

We now discuss some details of Algorithm~\ref{alg:NSGA-II}.
In line~3, common parent selection strategies include
fair selection, random selection, binary tournament
selection~\cite{DebPAM02}, and stochastic tournament
selection~\cite{BianQ22}.
In fair selection, each individual in $P_t$ is selected
as a parent exactly once.
In the original NSGA-II, offspring are generated via
crossover and mutation.
For pseudo-Boolean optimization problems, two commonly
used mutation operators are one-bit mutation and standard
bitwise mutation.
The former flips one bit chosen uniformly at random,
whereas the latter flips each bit independently with
probability $1/n$.

\paragraph{The Original Crowding Distance.}

The original crowding distance~\cite{DebPAM02} estimates
how crowded an individual is in the objective space by
considering each objective separately.
For each objective, the individuals are sorted in
non-decreasing order of their objective values.
The first and last individuals in each sorting are assigned
an infinite crowding distance.
For each of the remaining individuals, the crowding distance
contribution with respect to this objective is the normalized
difference between the objective values of its two neighbors.
The crowding distance of an individual is the sum of its
crowding distance contributions over all objectives.
Algorithm~\ref{alg:CD} gives the details.
\begin{algorithm}[!t]
\caption{Computation of the original crowding
distance~\cite{DebPAM02}}
\label{alg:CD}
\begin{algorithmic}[1]
\REQUIRE A nonempty multiset $S$ of individuals
\ENSURE The crowding distance $\mathrm{cDis}(x)$
        for each $x\in S$
\STATE $\mathrm{cDis}(x)\gets 0$ for all $x\in S$
\STATE $\ell\gets |S|$
\FOR{$i=1,\ldots,m$}
    \STATE Sort $S$ in non-decreasing order of $f_i$,
           obtaining $x_1,\ldots,x_\ell$
    \STATE $\mathrm{cDis}(x_1)\gets\infty$
    \STATE $\mathrm{cDis}(x_\ell)\gets\infty$
    \IF{$f_i(x_1)<f_i(x_\ell)$}
        \FOR{$j=2,\ldots,\ell-1$}
            \STATE $\displaystyle
                \mathrm{cDis}(x_j)\gets\mathrm{cDis}(x_j)
                +\frac{f_i(x_{j+1})-f_i(x_{j-1})}
                {f_i(x_\ell)-f_i(x_1)}$
        \ENDFOR
    \ENDIF
\ENDFOR
\end{algorithmic}
\end{algorithm}

For our negative results, we consider the NSGA-II with
the original crowding distance and either of the two survival
selection strategies.
The initial population $P_0$ consists of $N$ individuals
sampled independently and uniformly at random from
$\{0,1\}^n$.
We make no assumptions on how parents are selected or how
offspring are generated.
Consequently, our negative results also apply to the NSGA-II
employing crossover, unlike many previous theoretical
analyses~\cite{ZhengLD22,DoerrQ22ppsn,DangOS24,ZhengD25approx,
DoerrKK25}, which considered the mutation-only NSGA-II.
In line~4 of Algorithm~\ref{alg:CD}, we impose no restrictions
on how ties in objective values are broken.
For sequential survival selection, we follow the implementation
described in~\cite{KukkonenD06,ZhengD22gecco}.

\paragraph{The Truthful Crowding Distance.}

To overcome the difficulties of the NSGA-II in
many-objective optimization, Zheng, Gao, and
Doerr~\cite{ZhengGD26} proposed an alternative crowding
distance, called the \emph{truthful crowding distance}.
The main idea is to take into account all objectives
when computing the crowding distance contribution of
an individual with respect to each objective. 
Let $S$ be a nonempty multiset of pairwise non-dominated
individuals.
For each $j\in[m]$, let
$f_j^{\max}=\max_{x\in S}f_j(x)$ and
$f_j^{\min}=\min_{x\in S}f_j(x)$.
For any two individuals $x,y\in S$, we define their
normalized $L_1$ distance as
\[
    d(x,y):=\sum_{j=1}^{m}
    \frac{|f_j(x)-f_j(y)|}
    {f_j^{\max}-f_j^{\min}},
\]
where we regard $0/0$ as zero.
For each $i\in[m]$, the individuals in $S$ are sorted
in non-increasing order of $f_i$.
Following~\cite{ZhengGD26}, we assume
\emph{correlated tie-breaking}, that is, individuals
with identical objective vectors appear in the same
relative order in all $m$ sortings.
Let $S_{i,x}$ denote the set of individuals preceding
$x$ in the sorting with respect to $f_i$.
The truthful crowding distance of $x$ is defined as
\[
    \mathrm{tCD}(x):=
    \sum_{i=1}^{m}\min_{y\in S_{i,x}}d(x,y),
\]
where $\min\emptyset=\infty$.
Algorithm~\ref{alg:tCD} gives the details.
\begin{algorithm}[!t]
\caption{Computation of the truthful crowding
distance~\cite{ZhengGD26}}
\label{alg:tCD}
\begin{algorithmic}[1]
\REQUIRE A nonempty multiset $S$ of individuals
\ENSURE The truthful crowding distance $\mathrm{tCD}(x)$
        for each $x\in S$
\STATE $\mathrm{tCD}(x)\gets 0$ for all $x\in S$
\STATE $\ell\gets |S|$
\FOR{$i=1,\ldots,m$}
    \STATE Sort $S$ in non-increasing order of $f_i$
           with correlated tie-breaking, obtaining
           $x_{i,1},\ldots,x_{i,\ell}$
    \STATE $f_i^{\max}\gets f_i(x_{i,1})$,
           $f_i^{\min}\gets f_i(x_{i,\ell})$
\ENDFOR
\FORALL{$x,y\in S$}
    \STATE $\displaystyle
        d(x,y)\gets\sum_{j=1}^{m}
        \frac{|f_j(x)-f_j(y)|}
        {f_j^{\max}-f_j^{\min}}$
\ENDFOR
\FOR{$i=1,\ldots,m$}
    \STATE $\mathrm{tCD}(x_{i,1})\gets\infty$
    \FOR{$j=2,\ldots,\ell$}
        \STATE $\displaystyle
        \mathrm{tCD}(x_{i,j})\gets
        \mathrm{tCD}(x_{i,j})+
        \min_{1\leq k<j}d(x_{i,k},x_{i,j})$
    \ENDFOR
\ENDFOR
\end{algorithmic}
\end{algorithm}
Following~\cite{ZhengGD26}, we call the NSGA-II using
the truthful crowding distance the \emph{truthful NSGA-II}
(NSGA-II-T).
We refer to the NSGA-II-T employing sequential survival
selection as the \emph{sequential NSGA-II-T}.

For our positive results, we consider the sequential
NSGA-II-T with fair parent selection and standard bitwise
mutation without crossover.
That is, each individual in $P_t$ independently generates
exactly one offspring by standard bitwise mutation.


\subsection{Related Work}
\label{sec:previous-work}

In this subsection, we review existing theoretical results on the approximation ability of popular MOEAs. We first discuss the results for the NSGA-II and its variants, followed by those for other popular MOEAs.

Zheng and Doerr~\cite{ZhengD22gecco,ZhengD25approx} conducted the first theoretical study on the approximation ability of the NSGA-II. They considered the bi-objective \textsc{OneMinMax} benchmark and measured the approximation quality of a population by the maximal empty interval size (MEI), that is, the maximum difference between two consecutive objective values represented in the population with respect to one objective. For populations of size $N\geq 2$ containing both extreme points of the Pareto front, the optimal MEI is $\lceil n/(N-1)\rceil$.

For the original NSGA-II with population size $N=(n+1)/2$, they showed that, even when the combined parent and offspring population covers the entire Pareto front, the population obtained after survival selection has an MEI of $\Theta(\log n)$ with high probability, whereas the optimal MEI is only a constant. This result demonstrates that the original survival selection can destroy good approximations of the Pareto front. On the positive side, they proved that, for a population size $N\geq 4$, both the NSGA-II updating the crowding distance after each removal and the steady-state NSGA-II attain and maintain an MEI of at most $\max\{2n/(N-3),1\}$, together with both extreme points of the Pareto front, after an expected number of $O(Nn\log n)$ fitness evaluations under suitable parent selection and mutation strategies.

More recently, Zheng, Gao, and Doerr~\cite{ZhengGD26} proposed the truthful crowding distance to overcome the difficulties of the NSGA-II in covering Pareto fronts beyond two objectives. For the bi-objective \textsc{OneMinMax} benchmark, they further proved that the NSGA-II with sequential survival selection using the truthful crowding distance and population size $N\geq 2$ attains and maintains a slightly improved MEI bound of $\max\{2n/(N-1),1\}$, together with both extreme points of the Pareto front, within the same asymptotic expected runtime under suitable parent selection and variation strategies.

Besides the NSGA-II and its variants, approximation guarantees have also been established for other popular MOEAs. Deng, Zheng, and Doerr~\cite{DengZD25} established the first approximation guarantees for the NSGA-III on the bi-objective \textsc{OneMinMax} benchmark. For a population size $N<n+1$ and a number of reference points $2\leq N_r\leq N$, they proved that the NSGA-III attains and maintains an MEI of at most $\lceil(5-2\sqrt{2})n/(N_r-1)\rceil$, together with both extreme points of the Pareto front, after an expected number of $O(Nn^c\log n)$ fitness evaluations, where $c=\lceil 2(2-\sqrt{2})n/(N_r-1)\rceil$.

Alghouass et al.~\cite{AlghouassDKL25} proved that the steady-state SPEA2 with one-bit mutation and population size $\mu\leq n/3$ computes an optimal spread of solutions across the Pareto front of the bi-objective \textsc{OneMinMax} benchmark in an expected number of $O(\mu^2 n\log\mu\log n)$ fitness evaluations. In contrast, they showed that, starting from a particular initial population, the steady-state NSGA-II fails to compute an optimal spread within polynomial time with overwhelming probability.

Going beyond the \textsc{OneMinMax} benchmark, Li et al.~\cite{LiZZD25} established an expected runtime upper bound of $O(n^2\log n)$ fitness evaluations for the NSGA-II using the current crowding distance, the NSGA-III, the SMS-EMOA, and the SPEA2 to compute an additive $\varepsilon$-approximation of the Pareto front of the $\mathrm{LF}'_\varepsilon$ benchmark with suitable linear population sizes. These results provide theoretical evidence for the advantages of popular MOEAs over simpler algorithms such as the GSEMO in approximating Pareto fronts.

More recently, Tu, Zheng, and Doerr~\cite{TuZD27} established the first approximation guarantees for the standard MOEA/D on the same benchmark. Conditional on high-probability events, they proved matching expected runtime bounds of $\Theta(n\log^2 n)$ and $\Theta(n^{3/2}\log^2 n)$ fitness evaluations for the weighted-sum and Tchebycheff decomposition methods with $\Theta(\log n)$ and $\Theta(\sqrt{n}\log n)$ subproblems, respectively.

To the best of our knowledge, existing theoretical studies on the approximation ability of popular MOEAs have so far been restricted to bi-objective optimization problems. In particular, the approximation ability of the NSGA-II for problems with three or more objectives has not yet been investigated theoretically.

\section{Optimal Additive Approximation Error for a Class of Multi-Objective Problems}

Before analyzing the approximation ability of the NSGA-II, we first determine the optimal additive approximation error for a class of multi-objective optimization problems sharing the same Pareto front as the $m$-objective \OMM benchmark with an even number of objectives. This allows us to compare the approximation quality of the populations obtained by the NSGA-II with the best possible quality for the same population size.

The following lemma exploits the structure of the Pareto front to express the additive approximation error in a form more convenient for our analysis.

\begin{lemma}
\label{lem:m-eps-error}
    Let $m\geq 2$ be an even integer and let $n\in\mathbb{N}^*$ be divisible by $m/2$. Consider an \(m\)-objective maximization problem over $\{0,1\}^n$ whose Pareto front is \[\left\{
    \left(\frac {2n}m-a_1,a_1,\ldots,\frac {2n}m-a_{m/2}, a_{m/2}\right)
    \;\middle|\;a_i\in\left[0..\frac {2n}m\right]\right\}.\]
    For any nonempty population \(P\), define \[
    G(P)=\left\{(f_2(x),f_4(x),\ldots,f_m(x))\mid x\in P\right\}.\] Then $$\varepsilon(P)\ge \max_{b\in[0..2n/m]^{m/2}}\min_{a\in G(P)}\max_{i\in[m/2]}|a_i-b_i|.$$ 
    Equality holds if all individuals in \(P\) are Pareto optimal.
\end{lemma}

\begin{proof}
For $x\in P$, there is a Pareto-optimal solution $y$ such that $y\succeq x$, that is, $f_j(y)\ge f_j(x), j\in[m]$. Then for $i\in[m/2]$, we have \begin{equation}
f_{2i-1}(x)+f_{2i}(x) \le f_{2i-1}(y)+f_{2i}(y)=\frac {2n}{m}. 
\label{eq:objective-sum-bound}
\end{equation}
By the definition of $\eps(P)$, we have 
\begin{equation}
\begin{aligned}
\varepsilon&(P)
=\max_{v\in F^*}\min_{x\in P}
\max_{i\in[m]}(v_i-f_i(x))\\
&=\max_{v\in F^*}\min_{x\in P}
\max_{i\in[m/2]}
\max\{v_{2i-1}-f_{2i-1}(x),v_{2i}-f_{2i}(x)\}\\
&\ge \max_{v\in F^*}\min_{x\in P}
\max_{i\in[m/2]}
\max\left\{\left(\frac{2n}{m}-v_{2i}\right)-\left(\frac{2n}{m}-f_{2i}(x)\right),v_{2i}-f_{2i}(x)\right\}\\
&=\max_{v\in F^*}\min_{x\in P}
\max_{i\in[m/2]}|v_{2i}-f_{2i}(x)|,
\end{aligned}
\label{eq:additive-error-estimate}
\end{equation}
where the last inequality follows from~\eqref{eq:objective-sum-bound} and 
\begin{equation}
     v_{2i-1}+v_{2i}=\frac {2n}m
\label{eq:objective-def-eq}
\end{equation} for \(i\in[m/2]\). Also from~\eqref{eq:objective-def-eq}, we know that $v=(v_1, \ldots, v_m)\in F^*$ if and only if $(v_2, v_4, \ldots, v_m) \in [0..2n/m]^{m/2}.$ By the definition of \(G(P)\) and~\eqref{eq:additive-error-estimate}, we have 
\begin{equation*}
    \varepsilon(P)\ge
\max_{b\in[0..2n/m]^{m/2}}
\min_{a\in G(P)}
\max_{i\in[m/2]}|a_i-b_i|.\qedhere
\end{equation*}
Finally, if all individuals in \(P\) are Pareto-optimal, then~\eqref{eq:objective-sum-bound} holds with equality for all \(x\in P\) and \(i\in[m/2]\), implying equality in~\eqref{eq:additive-error-estimate}.
\end{proof}

To determine the optimal additive approximation error for a
given population size, we first give the following lemma, which addresses the converse
question of determining the minimum population size required to achieve an additive approximation error of at most $r$. 
The key idea of the proof is as follows. From Lemma~\ref{lem:pareto-optimal-less-eps}, it suffices to consider populations consisting only of Pareto-optimal solutions.
For the lower bound, we construct a subset of the Pareto front
such that each individual can approximate at most one point
in this subset within an additive error of $r$.
For the matching upper bound, we explicitly construct a population
of the same cardinality with additive approximation error at most $r$.

\begin{lemma}
\label{lem:least-population-size}
Consider an $m$-objective maximization problem $f$ as in Lemma~\ref{lem:m-eps-error}.
For any $r\in\mathbb{R}_{\geq 0}$, the minimum size of a
population $P$ satisfying $\eps(P)\leq r$ is
$\left\lceil\frac{2n/m+1}{2\lfloor r\rfloor+1}\right\rceil^{m/2}$.
\end{lemma}

\begin{proof}
    From Lemma~\ref{lem:pareto-optimal-less-eps}, it suffices
    to consider populations $P$ consisting solely of Pareto-optimal solutions.
    Then $\eps(P)\in \mathbb{N}$, and we know that $\eps(P)\le r$ holds if and only if $\eps(P)\le\lfloor r\rfloor$. Without loss of generality, we assume that $r$ is a non-negative integer.
    
    We first show that any population $P$ with $\eps(P)\le r$ has $|P|\ge \left\lceil\frac{2n/m+1}{2r+1}\right\rceil^{m/2}$. Let $B=\{k(2r+1)\mid k\in \mathbb{N}\}\cap [0..2n/m]$ and let $B^{m/2}$ denote the Cartesian product of $m/2$ copies of $B$. Then $|B^{m/2}|=\left\lceil\frac{2n/m+1}{2r+1}\right\rceil^{m/2}$, and thus we only need to prove $|P|\ge |B^{m/2}|$. To prove it, we now show that for any $a\in G(P)$, with $G(P)$ defined in Lemma~\ref{lem:m-eps-error}, there is at most one $b\in B^{m/2}$ such that $\max_{i\in[m/2]}|a_i-b_i|\le r$. Otherwise, 
    let distinct $b',b''\in B^{m/2}$ such that $\max_{i\in[m/2]}|a_i-b'_i|\le r$ and $\max_{i\in[m/2]}|a_i-b''_i|\le r$. Then, we easily know \begin{equation}
        \max_{i\in[m/2]}|b'_i-b''_i|\ge 2r+1, 
    \label{eq:source of contradiction}
    \end{equation} 
    However, \begin{equation*}
    \begin{split}
        \max_{i\in[m/2]}|b'_i-b''_i|&\le \max_{i\in[m/2]}\left(|b'_i-a_i|+|a_i-b''_i|\right)
        \\&\le\max_{i\in[m/2]}|b'_i-a_i|+\max_{i\in[m/2]}|a_i-b''_i|
        \le 2r, 
    \end{split}   
    \end{equation*}
    which contradicts~\eqref{eq:source of contradiction}. Now we ready to show $|P|\ge |B^{m/2}|$. If $|P|<|B^{m/2}|$, then $|G(P)|<|B^{m/2}|$. As discussed before, there exists $b\in B^{m/2}$ such that for any $a\in G(P)$, we have $\max_{i\in[m/2]}|a_i-b_i|>r$. Then Lemma~\ref{lem:m-eps-error} gives \begin{equation*}
    \begin{split}
        \eps(P)&=\max_{b\in[0..2n/m]^{m/2}}\min_{a\in G(P)}\max_{i\in[m/2]}|a_i-b_i|\\&\ge \max_{b\in B^{m/2}}\min_{a\in G(P)}\max_{i\in[m/2]}|a_i-b_i|\ge \min_{a\in G(P)}\max_{i\in[m/2]}|a_i-b_i|>r, 
    \end{split}
\end{equation*}
    which contradicts $\eps(P)\le r$. Therefore, $|P|\ge |B^{m/2}|=\left\lceil\frac{2n/m+1}{2r+1}\right\rceil^{m/2}$.

It remains to show that there is a population \(P\) of size \(\left\lceil\frac{2n/m+1}{2r+1}\right\rceil^{m/2}\) satisfying \(\varepsilon(P)\le r\).
Let $A=\left\{\min\{r+j(2r+1),2n/m\}\mid j\in\left[0..\left\lceil\frac{{2n}/{m}+1}{2r+1}\right\rceil-1\right]\right\}$, and let $A^{m/2}$ denote the Cartesian product of $m/2$ copies of $A$. Then $|A^{m/2}|=\left\lceil\frac{2n/m+1}{2r+1}\right\rceil^{m/2}$. Let $P$ consist of one Pareto-optimal solution with objective vector $(2n/m-a_1,a_1,\ldots,2n/m-a_{m/2},a_{m/2})$ for each $(a_1,\ldots,a_{m/2})\in A^{m/2}$.
Then $G(P)=A^{m/2}$ and $|P|=|A^{m/2}|$. We establish this by showing the fact that for any $b\in [0..2n/m]^{m/2}$, there is $a\in G(P)$ such that $|a_i-b_i|\le r$ holds for all $i\in [m/2]$. Since all individuals in $P$ are Pareto-optimal, together with the above fact, Lemma~\ref{lem:m-eps-error} gives \begin{equation*}
    \begin{split}
        \eps(P)&=\max_{b\in[0..2n/m]^{m/2}}\min_{a\in G(P)}\max_{i\in[m/2]}|a_i-b_i|\le r. 
    \end{split}
\end{equation*}
Noting already proved $G(P)=A^{m/2}$, to prove the above fact, we only need to show that for any $x\in [0..2n/m]$, there exists $y\in A$ such that $|x-y|\le r$. For any $x\in [0..2n/m]$, there is $j\in\left[0..\left\lceil\frac{{2n}/{m}+1}{2r+1}\right\rceil-1\right]$ such that $j(2r+1)\le x \le (j+1)(2r+1)-1$. Let $y= \min\{j(2r+1)+r,2n/m\}$. Then $y\in A$. Now we show $|x-y|\le r$. If $j(2r+1)+r\le 2n/m$, we have $|x-y|=|x-(j(2r+1)+r)|\le r$. If $j(2r+1)+r> 2n/m$, we also have $|x-y|=2n/m-x \le 2n/m -j(2r+1)<r$. Thus we prove this claim.
\end{proof}

The following theorem defines the optimal additive approximation
error $\eps_{\mathrm{opt}}(N)$ for a given population size $N$
and determines its exact value.
The key idea of the proof is as follows.
To prove the lower bound, we use Lemma~\ref{lem:least-population-size}
to derive a contradiction.
For the matching upper bound, we apply Lemma~\ref{lem:least-population-size} again to show the existence of a population of size at most $N$ attaining this bound.

\begin{theorem}
\label{theo:optimal-eps}
Let $m\geq 2$ be an even integer and let $n\in\mathbb{N}^*$ be divisible by $m/2$. Consider an \(m\)-objective maximization problem $f$ over $\{0,1\}^n$ whose Pareto front is \[\left\{
    \left(\frac {2n}m-a_1,a_1,\ldots,\frac {2n}m-a_{m/2}, a_{m/2}\right)
    \;\middle|\;a_i\in\left[0..\frac {2n}m\right]\right\}.\]
Let $N\in\mathbb{N}^*$ and $|F^*|=(2n/m+1)^{m/2}$.
Then
\[\eps_{\mathrm{opt}}(N)=
    \begin{cases}
        \left\lceil\frac{1}{2}
        \left(\frac{2n/m+1}{\lfloor N^{2/m}\rfloor}-1\right)
        \right\rceil,
        & 1\le N<|F^*|,\\
        0, & N\ge |F^*|.
    \end{cases}\]
\end{theorem}

\begin{proof}
From Lemma~\ref{lem:pareto-optimal-less-eps}, it suffices to consider populations $P$ consisting solely of Pareto-optimal solutions. Then $\eps(P)\in \mathbb{N}$. 

We first consider the case $1\le N<|F^*|$. Suppose, for contradiction, that there exists a population $P$ of size at most $N$ such that $\eps(P)<\left\lceil
\frac{1}{2}\left(\frac{2n/m+1}{\lfloor N^{2/m}\rfloor}-1\right)\right\rceil$, that is, $\eps(P)\le \left\lceil\frac{1}{2}\left(\frac{2n/m+1}{\lfloor N^{2/m}\rfloor}-1\right)\right\rceil-1$ as $\eps(P)\in \mathbb{N}$. From Lemma~\ref{lem:least-population-size}, we know the size of $P$ is at least \begin{equation*}
\begin{aligned}
&\left\lceil
\frac{2n/m+1}{
2\left(\left\lceil
\frac12\left(\frac{2n/m+1}{\lfloor N^{2/m}\rfloor}-1\right)
\right\rceil-1\right)+1}
\right\rceil^{m/2}=\left\lceil
\frac{2n/m+1}{
2\left(\left\lceil
\frac12\left(\frac{2n/m+1}{\lfloor N^{2/m}\rfloor}-1\right)
\right\rceil\right)-1}
\right\rceil^{m/2}\\&\ge
\left(\left\lfloor
\frac{2n/m+1}{
2\left(
\frac12\left(\frac{2n/m+1}{\lfloor N^{2/m}\rfloor}-1\right)+1
\right)-1}
\right\rfloor+1\right)^{m/2}=
\left(\left\lfloor
\frac{2n/m+1}{(2n/m+1)/\lfloor N^{2/m}\rfloor}
\right\rfloor+1\right)^{m/2}\\&=\left(\lfloor N^{2/m}\rfloor+1\right)^{m/2}>N, 
\end{aligned}
\end{equation*}
which contradicts $|P|\le N$. Hence, $\eps_{\operatorname{opt}}(N)\ge \left\lceil
\frac{1}{2}\left(\frac{2n/m+1}{\lfloor N^{2/m}\rfloor}-1\right)\right\rceil=:r^*$. Noting that \begin{equation*}
    \begin{aligned}
\left\lceil\frac{2n/m+1}{2r^*+1}\right\rceil^{m/2}&=\left\lceil
\frac{2n/m+1}{
2\left\lceil
\frac12\left(
\frac{2n/m+1}{\lfloor N^{2/m}\rfloor}-1
\right)\right\rceil+1}
\right\rceil^{m/2}\le
\left\lceil
\frac{2n/m+1}{
2\cdot\frac12\left(
\frac{2n/m+1}{\lfloor N^{2/m}\rfloor}-1
\right)+1}
\right\rceil^{m/2}\\
&=
\left\lceil
\frac{2n/m+1}{
\frac{2n/m+1}{\lfloor N^{2/m}\rfloor}}
\right\rceil^{m/2}=\lfloor N^{2/m}\rfloor^{m/2}\le N, 
\end{aligned}
\end{equation*} 
from Lemma~\ref{lem:least-population-size}, we know that there exists a population $P$ of size at most \(N\) satisfying $\eps(P)\le r^*=\left\lceil\frac{1}{2}\left(\frac{2n/m+1}{\lfloor N^{2/m}\rfloor}-1\right)\right\rceil$, and hence $\eps_{\operatorname{opt}}(N)= \left\lceil\frac{1}{2}\left(\frac{2n/m+1}{\lfloor N^{2/m}\rfloor}-1\right)\right\rceil$. 

For \(N\ge |F^*|\), let \(P\) contain at least one representative of each objective vector in \(F^*\). Then \(\eps(P)=0\) and hence \(\eps_{\operatorname{opt}}(N)=0\). Combining the two cases proves this lemma. 
\end{proof}

Theorem~\ref{theo:optimal-eps} shows that, for any even constant
$m\geq 4$ and $N<|F^*|$, we have $\eps_{\mathrm{opt}}(N)=\Theta(n/N^{2/m})$
for the class of $m$-objective optimization problems considered
above, in particular for the $m$-objective OMM benchmark. 
For $N\geq |F^*|$, we have $\eps_{\mathrm{opt}}(N)=0$, that is, attaining the optimal approximation error is equivalent to covering the entire Pareto front, as studied in~\cite{ZhengD24many}.
However, as we will show in the next section, even when the population size is an arbitrarily large constant multiple of the size of the Pareto front, the population obtained after survival selection of the NSGA-II on the $m$-objective OMM
benchmark fails to achieve even a constant additive approximation error with high probability.

\section{The NSGA-II Struggles with Approximation for Even $m\geq 4$}
\label{sec:m-negative}

Having determined the optimal additive approximation error in the previous section, we now investigate the approximation ability of the NSGA-II on the $m$-\OMM benchmark for any even constant $m\geq 4$. We show that, for a wide range of population sizes, the NSGA-II fails to efficiently obtain approximations of asymptotically optimal quality. These approximation difficulties arise from its survival selection mechanism, irrespective of whether the original or the sequential survival selection is employed.

\subsection{A Lower Bound on the Additive Approximation Error}

As in the analysis of Zheng and Doerr~\cite{ZhengD24many}, we first consider the initial population. To establish a runtime lower bound for obtaining a good approximation of the Pareto front, we first need to show that the initial population is unlikely to already provide such an approximation. The following lemma shows that, for any even constant $m\geq 2$ and polynomially bounded population size $N$, the uniformly sampled initial population has an additive approximation error of $\Theta(n)$ with high probability. This result applies to any MOEA using the same initialization strategy.

\begin{lemma}
\label{lem:m-initialization}
      Consider an algorithm optimizing the $m$-\OMM problem. Let \(P_0\) be its initial population of \(N\) individuals sampled independently and uniformly at random from \(\{0,1\}^n\). Then
\[\Pr\left[\eps(P_0)>\frac {n}{2m}\right]\ge 1-N\exp{\left(-\frac 18 n\right)}.
\]
\end{lemma}

\begin{proof}
    Consider $v=(0,\ldots,0)\in [0..2n/m]^{m/2}$.
    From Lemma~\ref{lem:m-eps-error}, we have
    \begin{equation}
    \begin{aligned}
    \eps(P_0)
    &\ge \min_{u\in G(P_0)}
        \max_{i\in[m/2]}|u_i|=\min_{x\in P_0}
        \max_{i\in[m/2]}|x^{(i)}|_1\ge \frac{2}{m}\min_{x\in P_0}|x|_1, 
    \end{aligned}
    \label{eq:m-eps-far-from-zero}
    \end{equation}
    where the second inequality uses $\frac m2 \max_{i\in[m/2]}|x^{(i)}|_1\ge \sum_{i=1}^{m/2}|x^{(i)}|_1 =|x|_1$. 
    Let $x_1,x_2,\ldots,x_N$ be the individuals in $P_0$. Since $|x_i|_1\sim\operatorname{Bin}(n,1/2)$, we have ${E}[|x_i|_1]=n/2$. Thus, Hoeffding's inequality~\cite[Theorem~1.10.7]{Doerr20probtools} gives \begin{equation*}
    \begin{aligned}
    \Pr\left[|x_i|_1\le\tfrac14n\right]
    &=\Pr\left[|x_i|_1\le\tfrac12n-\tfrac14n\right]\\&\le\exp\left(-\frac{2\cdot(\frac14n)^2}{n}\right)=\exp\left(-\tfrac18n\right).
    \end{aligned}
    \end{equation*}
From the union bound, we have
    \begin{equation}
    \begin{aligned}
    \Pr\left[\bigcup_{i=1}^{N}\left(|x_i|_1\le\tfrac14n\right)
    \right]\le
    \sum_{i=1}^{N}
        \Pr\left[|x_i|_1\le\tfrac14n\right]\le N\exp\left(-\tfrac18n\right).
    \end{aligned}
    \label{eq:m-initial-individual-one-bit}
    \end{equation}
    With~\eqref{eq:m-eps-far-from-zero} and~\eqref{eq:m-initial-individual-one-bit},
    we obtain
    \begin{equation*}
    \begin{aligned}
    \Pr\left[\eps(P_0)>\frac{n}{2m}\right]&=1-\Pr\left[
        \eps(P_0)\le\frac{n}{2m}
    \right]\ge 1-\Pr\left[
        \frac{2}{m}\min_{x\in P_0}|x|_1\le \frac {n}{2m}
    \right]\\&= 1-\Pr\left[
        \bigcup_{i=1}^{N}
        \left(|x_i|_1\le\frac14n\right)
    \right]\ge 1-N\exp\left(-\frac18n\right).
    \qedhere
    \end{aligned}
    \end{equation*}
\end{proof}

We now turn to the analysis of the populations obtained after survival selection.
We first recall two results from~\cite{ZhengD24many}. The first bounds the number of individuals with positive crowding distance in the combined parent and offspring
population $R_t$ by $4n+2m$.
In particular, for $N=\omega(n)$, all but a vanishing fraction of the individuals in $R_t$ have a crowding distance of zero.
The second allows us to analyze both survival selection strategies simultaneously.
\begin{lemma}
\textup{\cite[Lemma~1]{ZhengD24many}}
\label{lem:m-non-zero-individuals}
    Let $R$ be any population of $2N$ individuals in $\{0,1\}^n$ for the $m$-\OMM problem and let \(A=\{x\in R \mid \cDis(x)>0\}\). Then \(|A|\le4n+2m\). 
\end{lemma}

\begin{lemma}
\label{lem:m-survival-equivalence}
\textup{\cite[Proof in Theorem~1]{ZhengD24many}}
Let \(R \subseteq \{0,1\}^n\) be any population of \(2N\) individuals for the $m$-\OMM problem and $N\ge 4n+2m$. Let $P_1$ and $P_2$ be the populations obtained by applying the original survival selection and the sequential survival selection of \NSGA regarded in~\cite{KukkonenD06,ZhengD22gecco} to $R$, respectively, with ties in crowding distance broken uniformly at random.
{Both strategies start from the same objective-wise sortings, and the sequential strategy retains the relative order of surviving individuals in each sorting.}
Then $P_1$ and $P_2$ have the same distribution.
\end{lemma}


We now give a sufficient condition for the additive approximation error of a population $P$ to exceed a given value $r$ (see the following lemma).
This will allow us to reduce the analysis of the additive approximation error to a simple probabilistic argument.
Recall that each point on the Pareto front of $m$-\OMM is uniquely determined by its even-indexed objective values.
We can thus identify the Pareto front with $[0..2n/m]^{m/2}$.
For ease of notation, we say that a set $B\subseteq[0..2n/m]^{m/2}$ \emph{contains} an individual $x$ if $(f_2(x),f_4(x),\ldots,f_m(x))\in B$.
We observe from Lemma~\ref{lem:m-eps-error} that, to have $\eps(P)>r$, it suffices that, for some $b\in[r..2n/m-r]^{m/2}$, the set $\prod_{j=1}^{m/2}[b_j-r..b_j+r]$ contains no individual of $P$.
We therefore consider a collection of pairwise disjoint sets of this form and later show that, with high probability, at least one of them contains no individual after survival selection.

\begin{lemma}
\label{lem:m-eps-condition}
    Let $r$ be a non-negative integer with $r\le n/m$,
    $\ell=2r+1$, and
    $L=\left\lfloor\frac{2n/m+1}{\ell}\right\rfloor^{m/2}$.
    Consider $L$ disjoint sets in $[0..2n/m]^{m/2}$,
    defined by
    \[
        B_{\boldsymbol{i}}
        =\prod_{j=1}^{m/2}
        [i_j\ell..i_j\ell+\ell-1],
    \]
    where $\boldsymbol{i}=(i_1,\ldots,i_{m/2})\in
    \left[0..\left\lfloor
    \frac{2n/m+1}{\ell}\right\rfloor-1\right]^{m/2}$.
    For any nonempty population $P$ for the $m$-\OMM problem,
    if some set $B_{\boldsymbol{i}}$ contains no individual
    of $P$, then $\eps(P)>r$.
\end{lemma}

\begin{proof}
    Recall $G(P)$ defined in Lemma~\ref{lem:m-eps-error}. If $\eps(P)\le r$, then from Lemma~\ref{lem:m-eps-error}, we know that for $b'=(i_1\ell+r,\ldots,i_{m/2}\ell+r)\in [0..2n/m]^{m/2}$, there is $a'\in G(P)$ such that $\max_{j\in[m/2]} |b'_j-a'_j|\le \eps(P)\le r$. That is, $i_{j}\ell\le a'_j\le i_{j}\ell+2r$ holds for all $j\in [m/2]$. By the definition of $B_{\boldsymbol{i}}$, \(a'\in B_{\boldsymbol{i}}\) and thus \(B_{\boldsymbol{i}}\) contains at least one individual of \(P\), contradicting the assumption that \(B_{\boldsymbol{i}}\) contains no individual of \(P\). Hence, $\eps(P)>r$. 
\end{proof}

From Lemma~\ref{lem:m-non-zero-individuals}, for $N=\omega(n)$,
all but $O(n)$ individuals in the combined parent and offspring
population $R_t$ have zero crowding distance.
Consequently, from Lemma~\ref{lem:m-survival-equivalence},
both survival selection strategies remove $N$ individuals
uniformly at random without replacement from those with
zero crowding distance.
From Lemma~\ref{lem:m-eps-condition}, it thus suffices to show
that, with high probability, at least one of the sets
$B_{\boldsymbol{i}}$ contains no individual after survival
selection. 
We note that the number of individuals removed from any given
set $B_{\boldsymbol{i}}$ follows a hypergeometric distribution.
To facilitate our probabilistic analysis, we are particularly
interested in sets containing only few individuals, all of
which have zero crowding distance.
The following lemma gives a lower bound on the number of
such sets via a simple averaging argument.

\begin{lemma}
\label{lem:m-block-most-individuals}
    Let $R$ be defined as in
    Lemma~\ref{lem:m-non-zero-individuals}, and let
    $r$, $\ell$, $L$, and $B_{\boldsymbol{i}}$ be defined
    as in Lemma~\ref{lem:m-eps-condition}.
    Then at least $\frac{L}{2}-4n-2m$ sets contain at most
    $\left\lceil\frac{4N}{L}\right\rceil$ individuals of $R$,
    all of which have zero crowding distance.
\end{lemma}

\begin{proof}
    Since the \(L\) sets are pairwise disjoint and \(R\) contains \(2N\) individuals, fewer than \(\frac L2\) sets will contain more than \(\frac {4N}{L}\) individuals each. Otherwise, these sets would contain more than \(\frac L2\cdot\frac{4N}{L}=2N\) individuals in total, and thus a contradiction happens. Hence, at least \(\frac{L}{2}\) sets contain at most \(\lceil\frac {4N}L\rceil\) individuals each. From Lemma~\ref{lem:m-non-zero-individuals}, at most \(4n+2m\) sets contain individuals with positive crowding distance. Thus, at least \(\frac L2-4n-2m\) sets contain no individuals with positive crowding distance, and each contains at most \(\left\lceil\frac{4N}{L}\right\rceil\) individuals of \(R\). 
\end{proof}

We now give the result of the probabilistic analysis
discussed above.
The key idea is to first bound from below the probability
that a given set considered in
Lemma~\ref{lem:m-block-most-individuals} is empty after
survival selection.
We then exploit the negative association of the multivariate
hypergeometric distribution~\cite{JoagDevP83} to obtain
an upper bound on the probability that none of these sets
is empty.

\begin{lemma}
\label{lem:m-pro-estimate-general}
Let \(R\subseteq\{0,1\}^n\) be any population of \(2N\) individuals for the $m$-\OMM problem, and let \(r\) and \(L\) be as defined in Lemma~\ref{lem:m-block-most-individuals}, respectively. Let \(P\) be the population of \(N\) individuals selected from \(R\) by either the original survival selection of \NSGA or the sequential survival selection regarded in~\cite{KukkonenD06, ZhengD22gecco}, with ties in crowding distance broken uniformly at random. Let $N>4n+2m$ and \(L\ge4(4n+2m)\). Then \[\Pr\left[\eps(P)\le r\mid R\right]\le\exp\left(-\tfrac 14\,\left(\tfrac 13\right)^{\left\lceil\frac {4N}L\right\rceil}L\right).\]
\end{lemma}

\begin{proof}
Condition on $R$ and the initial objective-wise sortings. From 
Lemma~\ref{lem:m-survival-equivalence}, it suffices to consider
original survival selection. The estimates below hold for every
choice of these sortings, and hence also after conditioning only on $R$.

    Among the sets $B_{\boldsymbol{i}}$ defined in Lemma~\ref{lem:m-eps-condition}, consider those such that each contains no individual with positive crowding distance and at most $\left\lceil\frac{4N}{L}\right\rceil$ individuals of \(R\). Let $K$ be the number of such sets, and relabel them as $B_1,\cdots,B_K$ in an arbitrary order. Then from Lemma~\ref{lem:m-block-most-individuals}, we have $K\ge \frac L2-4n-2m\ge \frac{L}2-\frac L4$ as $L\ge4(4n+2m)$. For each $i\in [K]$, let \(s_i\) denote the number of individuals of $R$ contained in $B_i$. Let $Z$ denote the set of individuals in $R$ with zero crowding distance. From Lemma~\ref{lem:m-non-zero-individuals}, we have
$|Z|\geq 2N-(4n+2m)>N$ as $N>4n+2m$.
Then the $N$ deleted individuals are selected uniformly
at random from those with zero crowding distance.
Thus, the probability that all individuals in $B_i$
are among the $N$ deleted individuals is given by
\begin{equation}
\begin{aligned}
    \frac{\binom{|Z|-s_i}{N-s_i}}{\binom{|Z|}{N}}
    &=\frac{(|Z|-s_i)!\,N!}{(N-s_i)!\,|Z|!}=\prod_{j=0}^{s_i-1}\frac{N-j}{|Z|-j}=\prod_{j=0}^{s_i-1}
    \left(1-\frac{|Z|-N}{|Z|-j}\right)\\
    &\geq\prod_{j=0}^{s_i-1}
    \left(1-\frac{|Z|-N}{|Z|-\frac N2}\right)=\prod_{j=0}^{s_i-1}
    \frac{N-\frac N2}{|Z|-\frac N2}
    \geq\prod_{j=0}^{s_i-1}
    \frac{N-\frac N2}{2N-\frac N2}\\
    &=\left(\frac13\right)^{s_i}
    \geq\left(\frac13\right)^{\left\lceil\frac{4N}{L}\right\rceil},
\end{aligned}
\label{eq:m-delete-empty}
\end{equation}
where the fourth inequality uses $|Z|>N$ as discussed above
and $j\leq s_i-1\leq 4N/L\leq N/2$ as $s_i\leq\lceil 4N/L\rceil$ and $L\geq 4(4n+2m)\geq 8$ and the sixth inequality uses $|Z|\leq 2N$. 
    
    For each $i\in [K]$, let \(H_i\) denote the number of surviving individuals in \(B_i\) after survival selection, then the random variables \(H_1,\ldots,H_K\) follow a multivariate hypergeometric distribution and hence are negatively associated~\cite[see Section 3.1(c)]{JoagDevP83}. Then we obtain \begin{equation*}
    \begin{aligned}
    \Pr\left[\eps(P)\le r\mid R\right]
    &\le\Pr\left[H_i\ge1, i\in[1..K]\mid R\right]\\
    &\le\prod_{i=1}^{K}\Pr\left[H_i\ge1\mid R\right]\le\left(1-\left(\tfrac 13\right)^{\left\lceil\frac {4N}L\right\rceil}\right)^K\\
    &\le\exp\left(-K\left(\tfrac 13\right)^{\left\lceil\frac {4N}L\right\rceil}\right)\le\exp\left(-\tfrac 14\,\left(\tfrac 13\right)^{\left\lceil\frac {4N}L\right\rceil}L\right),
    \end{aligned}
    \end{equation*}
     where the first inequality follows from Lemma~\ref{lem:m-eps-condition}, the second inequality follows by negative association~\cite[Property~P3]{JoagDevP83}, the third inequality follows from~\eqref{eq:m-delete-empty}, and the last inequality holds for $K\ge \frac L4$ as shown before. 
\end{proof}

With a suitable choice of $r$ in
Lemma~\ref{lem:m-pro-estimate-general} and some technical
estimates, we obtain the following negative result for
both survival selection strategies of the NSGA-II.

\begin{theorem}
\label{theo:m-bad-approximation}
    Let $m\geq 4$ be an even integer and let $n\ge62$ be divisible by $m/2$. Let $a>0$ and $|F^*|=\left(\frac{2n}{m}+1\right)^{m/2}$. Consider the \NSGA optimizing the $m$-\OMM problem with a population size $N$ satisfying $4n+2m+1\le N\le a|F^*|$.
    For any generation $t\ge0$, let $R_t$ denote the combined parent and offspring population of size $2N$, and let $P_{t+1}$ denote the population of size $N$ obtained from $R_t$ by either the original survival selection or the sequential survival selection regarded in~\cite{KukkonenD06, ZhengD22gecco}, with ties in crowding distance broken uniformly at random. Then
    \[
    \begin{aligned}
    \Pr\left[
    \eps(P_{t+1})\ge
    \frac1{27}\min\left\{\left(\frac {|F^*|}n\right)^{\frac 2m},\left(\frac{{|F^*|}\ln |F^*|}{N}\right)^{\frac 2m}
    \right\}\,\middle|\,R_t\right]\ge1-\exp\left(-\frac{n^{1-\frac{\ln3}{8}}}
    {4\cdot3^{\lceil4a\rceil}}\right).
    \end{aligned}
    \]
\end{theorem}

\begin{proof}
    Recall $\ell$ and $L$ defined in Lemma~\ref{lem:m-block-most-individuals}. 
    Let $r=\left\lfloor\frac1{27}\min\left\{\left(\frac {|F^*|}n\right)^{2/m},\left(\frac{{|F^*|}\ln {|F^*|}}{N}\right)^{2/m}\right\}\right\rfloor$ in Lemma~\ref{lem:m-pro-estimate-general}. We prove this theorem in two cases.

    If $r\ge1$, {we have $r\le (2n/m+1)/27\le n/m$ since $2n/m\ge1$. Then} $\ell=2r+1\le3r\le\frac19\min\left\{
\left(\frac{|F^*|}{n}\right)^{2/m},
\left(\frac{|F^*|\ln|F^*|}{N}\right)^{2/m}
\right\}$ and thus we have
\begin{equation}
\begin{aligned}
    L&=\left\lfloor\frac{|F^*|^{2/m}}{\ell}
    \right\rfloor^{m/2}
    \ge\left(\frac89\right)^{m/2}
    \frac{|F^*|}{\ell^{m/2}}\ge\left(\frac89\right)^{m/2}
    \frac{9^{m/2}|F^*|}
    {\min\left\{\frac{|F^*|}{n},
    \frac{|F^*|\ln|F^*|}{N}\right\}}\\
    &=8^{m/2}\max\left\{n,\frac{N}{\ln|F^*|}\right\}\ge64\max\left\{n,\frac{N}{\ln|F^*|}\right\}
    \ge64n\\
    &\ge4(4n+2m),
\end{aligned}
\label{eq:m-L-estimate}
\end{equation}
where the second inequality uses $\lfloor x\rfloor\ge\frac89x$
for $x\ge9$ and
\[
    \frac{|F^*|^{2/m}}{\ell}
    \ge\frac{|F^*|^{2/m}}
    {\frac19\left(\frac{|F^*|}{n}\right)^{2/m}}
    =9n^{2/m}\ge9,
\]
the third inequality follows from the above upper bound on
$\ell$, the fifth inequality uses $m\ge4$, and the last
inequality holds as $m\le2n$. Together with $N>4n+2m$,
Lemma~\ref{lem:m-pro-estimate-general} gives
\begin{equation}
\begin{aligned}
    &\Pr\left[\eps(P_{t+1})\le r\mid R_t\right]\le\exp\left(-\frac L4
    \left(\frac13\right)^{\left\lceil\frac{4N}L\right\rceil}
    \right)
    \le\exp\left(-\frac L4
    \left(\frac13\right)^{\frac{4N}L+1}\right)\\
    &\le\exp\left(-\frac{8^{m/2}n}{12}
    \left(\frac13\right)^{\frac{4\ln|F^*|}{8^{m/2}}}
    \right)=\exp\left(-\frac{8^{m/2}n}{12}
    |F^*|^{-\frac{4\ln3}{8^{m/2}}}\right)\\
    &\le\exp\left(-\frac{8^{m/2}n}{12}
    (n+1)^{\frac m2\cdot
    \left(-\frac{4\ln3}{8^{m/2}}\right)}\right)=\exp\left(-\frac{8^{m/2}n}{12}
    (n+1)^{-\frac{2m}{8^{m/2}}\cdot\ln3}\right)\\
    &\le\exp\left(-\frac{16n}
    {3(n+1)^{\frac{\ln3}{8}}}\right)
    \le\exp\left(-\frac83n^{1-\frac{\ln3}{8}}\right)\le\exp\left(-\frac{n^{1-\frac{\ln3}{8}}}
    {4\cdot3^{\lceil4a\rceil}}\right),
\end{aligned}
\label{eq:m-case-1}
\end{equation}
where the third inequality follows from
$L\ge 8^{m/2}\max\{n,N/\ln|F^*|\}$
in~\eqref{eq:m-L-estimate}, which gives $ \frac{L}{12}\ge\frac{8^{m/2}n}{12}$ and $\frac{4N}{L}\le\frac{4\ln|F^*|}{8^{m/2}},$
the fifth inequality uses
$|F^*|=(2n/m+1)^{m/2}\le(n+1)^{m/2}$ as $m\ge 4$,
the seventh inequality uses $8^{m/2}\ge64$ and
$\frac{2m}{8^{m/2}}\le\frac18$ as $m\ge4$,
the eighth inequality holds since $(n+1)^{\frac{\ln3}{8}}
    \le(2n)^{\frac{\ln3}{8}}
    \le2n^{\frac{\ln3}{8}}$, 
and the last inequality follows from
$\frac83\ge\frac{1}{4\cdot3^{\lceil4a\rceil}}$
as $a>0$.

If $r=0$, then $\ell=1$ and we have
\begin{equation*}
\begin{aligned}
L&=|F^*|=\left(1+\frac {2n}{m}\right)\left(1+\frac{2n}{m}\right)^{\frac m2-1}\\
&\ge \left(1+\frac {2n}{m}\right)\left(1+\left(\frac m2-1\right)\frac{2n}{m}
+\binom{\frac m2-1}{2}\left(\frac{2n}{m}\right)^2\right)\\
&\ge  \left(1+\frac {2n}{m}\right)\left(1+\left(\frac m2-1\right)\frac{2n}{m}
+\binom{\frac m2-1}{2}\left(\frac{2n}{m}\right)\right)\\&= \left(1+\frac {2n}{m}\right)\left(1+\frac{\frac m2(\frac m2-1)}2\cdot\frac{2n}{m}\right)\ge\left(1+\frac {2n}{m}\right)\frac{m(n+2)}{8}\\&\ge\left(1+\frac {2n}{m}\right)\cdot8m=4(4n+2m), 
\end{aligned}
\end{equation*}
where the first inequality follows from the binomial theorem, the second uses $\frac {2n}m\ge1$, the third follows from $1+\frac 12 \left(\frac m2-1\right)n-\frac 18m(n+2)=\frac 18(m-4)(n-2)\ge0$, and the fourth holds since $n\ge62$. Thus, Lemma~\ref{lem:m-pro-estimate-general} gives 
\begin{equation}
    \begin{aligned}
\Pr&\left[\eps(P_{t+1})\le0\mid R_t\right]
\le\exp\left(-\frac {|F^*|}4 3^{-{\left\lceil\frac {4N}{|F^*|}\right\rceil}}\right)\\
&\le\exp\left(-\frac{|F^*|}{4\cdot3^{\lceil4a\rceil}}\right)
\le\exp\left(
-\frac{n^{1-\frac{\ln3}{8}}}{4\cdot3^{\lceil4a\rceil}}
\right),
    \end{aligned}
\label{eq:m-case-2}
\end{equation}
where the second inequality holds as $N\le a|F^*|$, and the last inequality follows from $|F^*|=(\frac {2n}{m}+1)^{m/2}\ge \frac {2n}{m}\cdot \frac m2+1=n+1\ge n^{1-\frac {\ln 3}8}$ by Bernoulli inequality.

Combining with~\eqref{eq:m-case-1} and~\eqref{eq:m-case-2}, we have
\begin{equation*}
    \Pr\left[\eps(P_{t+1})\le r\mid R_t\right]\le \exp\left(
-\frac{n^{1-\frac{\ln3}{8}}}{4\cdot3^{\lceil4a\rceil}}
\right).
\end{equation*}
Therefore, we obtain
\begin{equation*}
\begin{split}
\Pr&\left[\eps(P_{t+1})\ge \frac1{27}\min\left\{\left(\frac {|F^*|}n\right)^{\frac 2m},\left(\frac{{|F^*|}\ln {|F^*|}}{N}\right)^{\frac 2m}\right\}\middle|\ R_t\right]\\
&\ge1-\Pr\left[\eps(P_{t+1})\le r\mid R_t\right]\ge1-\exp\left(-\frac{n^{1-\frac{\ln3}{8}}}{4\cdot3^{\lceil4a\rceil}}
\right).\qedhere
\end{split}
\end{equation*}
\end{proof}

\subsection{Discussion}

We now discuss the implications of Theorem~\ref{theo:m-bad-approximation} for the approximation ability of the \NSGA. Since the optimal additive approximation error is positive for $N<|F^*|$ and zero for $N\geq |F^*|$, we discuss these two cases separately.

We first consider the case where the population size is insufficient to cover the entire Pareto front. For the \NSGA with a population size $N=\omega(n)$ satisfying $N<|F^*|$ and either the original or the sequential survival selection, Theorem~\ref{theo:m-bad-approximation} shows that, for any even constant $m\geq 4$ and any $t\geq 0$, irrespective of $R_t$, the population $P_{t+1}$ satisfies
\[
    \eps(P_{t+1})=\Omega\left(\min\left\{n^{1-\frac{2}{m}},n\left(\frac{\ln n}{N}\right)^{\frac{2}{m}}\right\}\right)
\]
with probability at least $1-\exp(-\Omega(n^{1-\ln 3/8}))$. Recall from Theorem~\ref{theo:optimal-eps} that $\eps_{\mathrm{opt}}(N)=\Theta(n/N^{2/m})$ for $N<|F^*|$. Consequently, with the same probability, we have
\[
    \frac{\eps(P_{t+1})}{\eps_{\mathrm{opt}}(N)}=\Omega\left(\min\left\{\left(\frac{N}{n}\right)^{\frac{2}{m}},(\ln n)^{\frac{2}{m}}\right\}\right)=\omega(1).
\]
Hence, even on the simple $m$-\OMM benchmark, the additive approximation error of the population obtained by the survival selection of the \NSGA is asymptotically larger than the best possible error for the same population size. We note that these approximation difficulties arise from survival selection, irrespective of how the combined parent and offspring population is generated. For population sizes $N=\Theta(n)$, however, our lower bound does not establish an asymptotic gap between the approximation error of the \NSGA and the optimal approximation error.

We next consider population sizes that permit the entire Pareto front to be covered. Zheng and Doerr~\cite{ZhengD24many} showed that the \NSGA misses a constant fraction of the Pareto front of $m$-\OMM even when the population size is an arbitrarily large constant multiple of the Pareto front size. However, this result does not rule out the possibility that the missing objective vectors can still be well approximated by the population. Our Theorem~\ref{theo:m-bad-approximation} shows that, for any even constant $m\geq 4$ and $N=\Theta(|F^*|)$, the additive approximation error of $P_{t+1}$ is $\Omega((\ln n)^{2/m})$ with high probability. In particular, even for $N=a|F^*|$ with an arbitrarily large constant $a\geq 1$, for which $\eps_{\mathrm{opt}}(N)=0$, the population obtained after survival selection fails to achieve even a constant additive approximation error with high probability. Hence, our result goes beyond the previously established coverage difficulties by showing that some Pareto-optimal objective vectors cannot even be approximated with a constant additive error by the resulting population.

We finally show that, for the range of population sizes considered in Theorem~\ref{theo:m-bad-approximation}, the above approximation difficulties persist for superpolynomially many generations with high probability when starting from a uniformly sampled initial population. To this end, let
\[
    r^*:=\frac{1}{27}\min\left\{\left(\frac{|F^*|}{n}\right)^{2/m},\left(\frac{|F^*|\ln |F^*|}{N}\right)^{2/m}\right\}.
\]
For any $T\in\mathbb{N}^*$, we obtain
\[
\begin{aligned}
    \Pr&\left[\min_{0\leq t\leq T}\eps(P_t)<r^*\right]
    \leq \Pr\left[\eps(P_0)\leq\frac{n}{2m}\right]+\sum_{t=0}^{T-1}\Pr\left[\eps(P_{t+1})<r^*\right]\\
    &=\Pr\left[\eps(P_0)\leq\frac{n}{2m}\right]+\sum_{t=0}^{T-1}E\left[\Pr\left[\eps(P_{t+1})<r^*\mid R_t\right]\right]\\
    &\leq N\exp\left(-\frac{n}{8}\right)+T\exp\left(-\frac{n^{1-\frac{\ln 3}{8}}}{4\cdot 3^{\lceil 4a\rceil}}\right),
\end{aligned}
\]
where the first inequality follows from a union bound and the fact that $r^*\leq n/(2m)$ for all sufficiently large $n$ as $r^*=o(n)$, the equality follows from the law of total expectation, and the last inequality follows from Lemma~\ref{lem:m-initialization} and Theorem~\ref{theo:m-bad-approximation}. Choosing $T=\lfloor\exp(cn^{1-\ln 3/8})\rfloor$ for a sufficiently small constant $c>0$, we see that the above probability is at most $\exp(-\Omega(n^{1-\ln 3/8}))$. Consequently, the number of generations required by the \NSGA to obtain a population with an additive approximation error smaller than $r^*$ is lower bounded by $\exp(\Omega(n^{1-\ln 3/8}))$, both in expectation and with high probability.

\section{The NSGA-II Struggles with Approximation Already for $m=3$}

The previous section reveals substantial approximation difficulties of the NSGA-II on $m$-\OMM for any even constant $m\geq 4$. A natural question is whether these difficulties arise already when the number of objectives increases from two to three. Since the $m$-\OMM benchmark is defined only for even numbers of objectives, we now consider the three-objective version of \OMM introduced in~\cite{ZhengD24many}. We first determine the asymptotic order of the optimal additive approximation error and then show that both survival selection strategies of the NSGA-II encounter similar approximation difficulties already for three objectives.

\subsection{The Optimal $\varepsilon$ for $3$-\OMM}
As in our analysis of $m$-\OMM for even $m \ge 4$, we first
determine the asymptotic order of the optimal additive
approximation error for 3-\OMM.
We note that the Pareto fronts of 3-\OMM and 4-\OMM are
closely related and that the asymptotic order of the optimal
additive approximation error for 3-\OMM can be derived
from that for 4-\OMM.
For any nonempty population $P$, let $\eps_3(P)$ and
$\eps_4(P)$ denote the additive approximation errors of
$P$ on 3-\OMM and 4-\OMM, respectively.
Let $G(P)=\{(|x^{(1)}|_1,|x^{(2)}|_1)\mid x\in P\}$, 
where $x^{(1)}$ and $x^{(2)}$ denote the first and second halves of $x$, respectively.
By the definition of 3-\OMM, we have
\begin{equation*}
\begin{aligned}
    \eps_3(P)
    &=\max_{b\in[0..n/2]^2}\min_{a\in G(P)}
    \max\{a_1+a_2-b_1-b_2,b_1-a_1,b_2-a_2\}\\
    &\geq\max_{b\in[0..n/2]^2}\min_{a\in G(P)}
    \max\left\{\frac{a_1-b_1}{2},
    \frac{a_2-b_2}{2},b_1-a_1,b_2-a_2\right\}\\
    &\geq\frac12\max_{b\in[0..n/2]^2}\min_{a\in G(P)}
    \max\{|a_1-b_1|,|a_2-b_2|\}=\frac12\eps_4(P),
\end{aligned}
\label{eq:3-4-eps-lower}
\end{equation*}
where the first inequality follows from $\max\{x,y\}\geq(x+y)/2$ with $x=a_1+a_2-b_1-b_2$ and $y=b_i-a_i$ for each $i\in[2]$ and the last equality follows from Lemma~\ref{lem:m-eps-error}.
On the other hand, we easily see that
\begin{equation*}
\begin{aligned}
    \eps_3(P)
    &\leq\max_{b\in[0..n/2]^2}\min_{a\in G(P)}
    \left(|a_1-b_1|+|a_2-b_2|\right)\\
    &\leq2\max_{b\in[0..n/2]^2}\min_{a\in G(P)}
    \max\{|a_1-b_1|,|a_2-b_2|\}=2\eps_4(P).
\end{aligned}
\label{eq:3-4-eps-upper}
\end{equation*}
Let $\eps_{\mathrm{opt}}^{(3)}(N)$ and $\eps_{\mathrm{opt}}^{(4)}(N)$ denote the optimal additive approximation errors for 3-\OMM and 4-\OMM, respectively.
From the above argument, we have 
\[
    \frac12\eps_{\mathrm{opt}}^{(4)}(N)
    \leq\eps_{\mathrm{opt}}^{(3)}(N)
    \leq2\eps_{\mathrm{opt}}^{(4)}(N),
\]
Together with Theorem~\ref{theo:optimal-eps}, this gives the following theorem.

\begin{theorem}
\label{theo:3-optimal-eps}
    Consider the 3-\OMM benchmark with an even problem
    size $n$ and let $|F^*|=(n/2+1)^2$.
    For $1\leq N<|F^*|$, we have
    \[
        \frac12\left\lceil\frac12
        \left(\frac{n/2+1}{\lfloor\sqrt{N}\rfloor}-1\right)
        \right\rceil
        \leq \eps_{\mathrm{opt}}(N)
        \leq 2\left\lceil\frac12
        \left(\frac{n/2+1}{\lfloor\sqrt{N}\rfloor}-1\right)
        \right\rceil.
    \]
    For $N\geq |F^*|$, we have $\eps_{\mathrm{opt}}(N)=0$.
\end{theorem}

Theorem~\ref{theo:3-optimal-eps} shows that the optimal additive approximation error for 3-\OMM is $\eps_{\mathrm{opt}}(N)=\Theta(n/\sqrt{N})$ for $N<|F^*|$.
For $N\geq |F^*|$, as for $m$-\OMM with even $m$, we have $\eps_{\mathrm{opt}}(N)=0$, that is, attaining the optimal additive approximation error is equivalent to covering the entire Pareto front.
However, as we shall show below, even when the population size is an arbitrarily large constant multiple of the Pareto front size, the population obtained after survival selection of the \NSGA fails to achieve even a constant additive approximation error with high probability.

\subsection{A Lower Bound on the Additive Approximation Error}

We now show that the \NSGA encounters similar approximation
difficulties already on \threeoneminmax.
Since our analysis largely follows that for $m$-\OMM with
even $m\geq 4$, we restrict ourselves to pointing out the
necessary modifications.

As in our analysis of $m$-\OMM, we first show that, for
any polynomially bounded population size, the additive
approximation error of the initial population is $\Theta(n)$
with high probability.

\begin{lemma}
\label{lem:3-initialization}
    Consider an algorithm optimizing the \threeoneminmax
    problem.
    Let $P_0$ be its initial population of $N$ individuals
    sampled independently and uniformly at random from
    $\{0,1\}^n$.
    Then
    \[
        \Pr\left[\eps(P_0)>\tfrac14n\right]
        \geq 1-N\exp\left(-\tfrac18n\right).
    \]
\end{lemma}

\begin{proof}
    Consider $v=(n,0,0)\in F^*$.
    From Lemma~\ref{lem:approximation-error}, we have
    \begin{equation*}
    \begin{aligned}
        \eps(P_0)
        &\geq\min_{x\in P_0}
        \max\{n-f_1(x),-f_2(x),-f_3(x)\}\\
        &=\min_{x\in P_0}(n-f_1(x))
        =\min_{x\in P_0}|x|_1.
    \end{aligned}
    \end{equation*}
    Using this in place of~\eqref{eq:m-eps-far-from-zero}
    in the proof of Lemma~\ref{lem:m-initialization},
    together with~\eqref{eq:m-initial-individual-one-bit},
    proves the lemma.
\end{proof}

We now turn to the analysis of the populations obtained after survival selection.
We recall the following two results from~\cite{ZhengD24many}, which are the three-objective counterparts of Lemmas~\ref{lem:m-non-zero-individuals} and~\ref{lem:m-survival-equivalence}, respectively.

\begin{lemma}
\textup{~\cite[Lemma~2]{ZhengD24many}}
\label{lem:non-zero-individuals}
    Let \(R\subseteq \{0,1\}^n\) be any population of \(2N\) individuals for the \threeoneminmax problem and let \(A=\{x\in R \mid \operatorname{CD}(x)>0\}\). Then \(|A|\le4n+6\). 
\end{lemma}

\begin{lemma}
\label{lem:survival-equivalence}
\textup{\cite[Proof in Theorem~4]{ZhengD24many}}
Let $R$ be any population of $2N$ individuals for the \threeoneminmax problem and $N\ge4n+6$. Let $P_1$ and $P_2$ be the populations obtained by applying the original survival selection and the sequential survival selection of \NSGA regarded in~\cite{KukkonenD06,ZhengD22gecco} to $R$, respectively, with ties in crowding distance broken uniformly at random. {Both strategies start from the same objective-wise sortings, and the sequential strategy retains the relative order of surviving individuals in each sorting.}
Then $P_1$ and $P_2$ have the same distribution.
\end{lemma}


To give a sufficient condition for the additive approximation
error of a population $P$ on \threeoneminmax to exceed a
given value $r$, we consider a collection of disjoint sets
in $[0..n/2]^2$, as in our analysis of $m$-\OMM.
However, due to the different structure of the Pareto front
of \threeoneminmax, we need to slightly adjust the sizes
of these sets.
We note that, for an individual $x$ with objective vector
$(n-a_1-a_2,a_1,a_2)$ to approximate a Pareto front point
$(n-b_1-b_2,b_1,b_2)$ within an additive error of $r$,
we need $a_1+a_2\leq b_1+b_2+r,\ 
    a_1\geq b_1-r,\  a_2\geq b_2-r$. 
This implies $b_i-r\leq a_i\leq b_i+2r$ for $i\in[2]$.
We therefore consider intervals of $3r+1$ consecutive
integers instead of $2r+1$ as for $m$-\OMM.
As before, we say that a set $B\subseteq[0..n/2]^2$
\emph{contains} an individual $x$ if $(f_2(x),f_3(x))\in B$. 
{We first give the analogue of Lemma~\ref{lem:m-eps-condition}.}

\begin{lemma}
\label{lem:eps-condition}
    Let $r$ be a non-negative integer with $r\leq n/6$,
    $\ell=3r+1$, and
    $L=\left\lfloor\frac{n/2+1}{\ell}\right\rfloor^2$.
    Consider $L$ disjoint sets in $[0..n/2]^2$, defined by
    \[
        B_{ij}=[i\ell..i\ell+\ell-1]
        \times[j\ell..j\ell+\ell-1],
    \]
    where $0\leq i,j<\lfloor(n/2+1)/\ell\rfloor$.
    For any nonempty population $P$ for the \threeoneminmax
    problem, if some block $B_{ij}$ contains no individual
    of $P$, then $\eps(P)>r$.
\end{lemma}

\begin{proof}
    If $\eps(P)\le r$, then for $v^*=\left(n-(i\ell+r)-(j\ell+r),i\ell+r,j\ell+r\right)\in F^*$, there is $x\in P$ such that $\max_{i\in[1..3]} v^*_i-f_i(x)\le \eps(P)\le r$. That is, $f_2(x)\ge (i\ell+r)-r=i\ell$, $f_3(x)\ge (j\ell+r)-r=j\ell$, and $n-f_2(x)-f_3(x)\ge n-(i\ell+r)-(j\ell+r)-r=n-i\ell-j\ell-3r$. Thus, 
    \begin{equation*}
    \begin{aligned}
        f_2(x)&\le i\ell+j\ell+3r-f_3(x)\le i\ell+j\ell+3r-j\ell=i\ell+3r. 
    \end{aligned}
    \end{equation*}
    Then $i\ell\le f_2(x)\le i\ell+3r$ and similarly $j\ell\le f_3(x)\le j\ell+3r$. Thus, \((f_2(x),f_3(x))\in B_{ij}\), contradicting the assumption that \(B_{ij}\) contains no individual of \(P\). Hence, $\varepsilon(P)>r$. 
\end{proof}

We next give the analogue of Lemma~\ref{lem:m-block-most-individuals} for \threeoneminmax.

\begin{lemma}
\label{lem:block-most-individuals}
    Let $R$ be defined as in
    Lemma~\ref{lem:non-zero-individuals}, and let
    $r$, $\ell$, $L$, and $B_{ij}$ be defined as in
    Lemma~\ref{lem:eps-condition}.
    Then at least $\frac{L}{2}-4n-6$ sets contain at most
    $\left\lceil\frac{4N}{L}\right\rceil$ individuals of $R$,
    all of which have zero crowding distance.
\end{lemma}

\begin{proof}
    By the same averaging argument as in the proof of
    Lemma~\ref{lem:m-block-most-individuals}, at least
    $L/2$ sets contain at most $\lceil 4N/L\rceil$
    individuals each.
    From Lemma~\ref{lem:non-zero-individuals}, at most $4n+6$
    of these sets contain an individual with positive
    crowding distance.
    This proves the lemma.
\end{proof}

Replacing $4n+2m$ by $4n+6$ and using Lemmas~\ref{lem:non-zero-individuals},
\ref{lem:survival-equivalence}, \ref{lem:eps-condition}, and \ref{lem:block-most-individuals} in place of their $m$-objective counterparts in the proof of Lemma~\ref{lem:m-pro-estimate-general}, we obtain the following result.

\begin{lemma}
\label{lem:pro-estimate-general}
Let $R$ be any population of $2N$ individuals for the \threeoneminmax problem. Let $r$ and \(L\) be defined as in Lemma~\ref{lem:eps-condition}, and let \(P\) be the population of \(N\) individuals selected from \(R\) by either the original or the sequential survival selection of \NSGA regarded in~\cite{KukkonenD06,ZhengD22gecco},  with ties in crowding distance broken uniformly at random. Let \(N>4n+6\) and \(L\ge4(4n+6)\). Then \[\Pr\left[\eps(P)\le r\mid R\right]\le\exp\left(-\tfrac 14\,\left(\tfrac 13\right)^{\left\lceil\frac {4N}L\right\rceil}L\right).\]
\end{lemma}

With a suitable choice of $r$ in Lemma~\ref{lem:pro-estimate-general} and some elementary estimates, we obtain the following negative result for both survival selection strategies of the \NSGA on \threeoneminmax.

\begin{theorem}
\label{theo:three-omm-bad-approximation}
    Let $n\ge62$ be even, $a>0$, and $|F^*|=\left(\frac{n}{2}+1\right)^{2}$. Consider the \NSGA optimizing the \threeoneminmax problem with a population size \(N\) satisfying \(4n+7\le N\le a|F^*|\). For any generation $t\ge0$, let $R_t$ denote the combined parent and offspring population of size $2N$, and let $P_{t+1}$ denote the population of size $N$ obtained from $R_t$ by either the original survival selection or the sequential survival selection regarded in~\cite{KukkonenD06, ZhengD22gecco}, with ties in crowding distance broken uniformly at random. Then 
\[
\begin{aligned}
\Pr\left[\varepsilon(P_{t+1})\ge
\frac1{36}\min\left\{\sqrt n,\sqrt{\frac{|F^*|\ln |F^*|}{N}}
\right\}\,\middle|\,R_t\right]\ge1-\exp\left(-\frac{|F^*|^{\frac12-\frac{\ln3}{16}}}{4\cdot3^{\lceil4a\rceil}}
\right).
\end{aligned}
\]
\end{theorem}

\begin{proof}
    Recall that $\ell$ and $L$ are defined in Lemma~\ref{lem:eps-condition}. Let $r=\left\lfloor\frac{1}{36}\min\left\{\sqrt n,\sqrt{\frac{|F^*|\ln |F^*|}{N}}\right\}\right\rfloor$ in Lemma~\ref{lem:pro-estimate-general}. We prove this theorem in two cases. 

    If $r\ge1$, {we have $r\le\sqrt n/36\le n/6$. Then} $\ell=3r+1\le4r\le\frac{1}{9}\min\left\{\sqrt n,\sqrt{\frac{|F^*|\ln |F^*|}{N}}\right\}$ and thus we have  
    \begin{equation}
        \begin{aligned}
        L&=\left\lfloor\frac{\sqrt {|F^*|}}{\ell}\right\rfloor^2\ge\frac{64|F^*|}{81\ell^2}\ge\frac{64|F^*|}{\left(\min\left\{\sqrt n,\sqrt{\frac{|F^*|\ln |F^*|}{N}}\right\}\right)^2}\\
        &=64\max\left\{\frac {|F^*|}n,\frac N{\ln {|F^*|}}\right\}\ge \frac{64|F^*|}{n}=16n+64+\frac{64}{n}\ge4(4n+6), 
        \end{aligned}
    \label{eq:L-estimate}
    \end{equation}
    where the first inequality uses $\frac {|F^*|^{1/2}}{\ell}\ge\frac{9{|F^*|}^{1/2}}{\sqrt n}=\frac{9(n/2+1)}{\sqrt n}>9$ as $n\ge 62$ and $\lfloor x\rfloor\ge \frac 89 x$ for $x\ge 9$.  
Together with $N>4n+6$, Lemma~\ref{lem:pro-estimate-general} gives \begin{equation}
    \begin{aligned}
\Pr&\left[\varepsilon(P_{t+1})\le r\mid R_t\right]
\le\exp\left(-\frac L4 \left(\frac13\right)^{\left\lceil\frac {4N}L\right\rceil}\right)\le \exp\left(-\frac L4 \left(\frac13\right)^{\frac {4N}L+1}\right)\\
&\le\exp\left(
-\frac{16|F^*|}{3n}{|F^*|}^{-\frac {\ln3}{16}}
\right)\le\exp\left(
-\frac83{|F^*|}^{\frac12-\frac{\ln3}{16}}
\right)\\
&\le \exp\left(
-\frac{|F^*|^{\frac12-\frac{\ln3}{16}}}{4\cdot3^{\lceil4a\rceil}}
\right), 
\end{aligned}
\label{eq:case-1}
\end{equation}
where the third inequality holds for $L\ge \frac{64|F^*|}{n}$ and $L\ge\frac{64N}{\ln |F^*|}$ from~\eqref{eq:L-estimate}, and the fourth inequality follows from $n \le 2\sqrt{(\frac n2 +1)^2}=2{|F^*|}^{1/2}$. 

If $r=0$, then \(\ell=1\) and \(L=|F^*|=(n/2+1)^2\ge 4(4n+6)\) as $n\ge 62$. Thus, Lemma~\ref{lem:pro-estimate-general} gives \begin{equation}
    \begin{aligned}
\Pr&\left[\varepsilon(P_{t+1})\le0\mid R_t\right]
\le\exp\left(-\frac {|F^*|}4 \left(\frac 13\right)^{{\lceil\frac {4N}{|F^*|}}\rceil}\right)\\
&\le\exp\left(-\frac{|F^*|}{4\cdot3^{\lceil4a\rceil}}\right)\le\exp\left(
-\frac{|F^*|^{\frac12-\frac{\ln3}{16}}}{4\cdot3^{\lceil4a\rceil}}
\right), 
\end{aligned}
\label{eq:case-2}
\end{equation}
where the second inequality holds as $N\le a|F^*|$. 

Combining with~\eqref{eq:case-1} and~\eqref{eq:case-2}, we have 
\begin{equation*}
    \Pr\left[\varepsilon(P_{t+1})\le r\mid R_t\right]\le \exp\left(
-\frac{|F^*|^{\frac12-\frac{\ln3}{16}}}{4\cdot3^{\lceil4a\rceil}}
\right). 
\end{equation*} Therefore, we obtain \begin{equation*}
\begin{split}
\Pr&\left[\varepsilon(P_{t+1})\ge \frac{1}{36}\min\left\{\sqrt n,\sqrt{\frac{|F^*|\ln |F^*|}{N}}\right\}\middle |\  R_t\right]\\
&\ge 1-\Pr\left[\varepsilon(P_{t+1})\le r\mid R_t\right]
\ge 1-\exp\left(-\frac{|F^*|^{\frac12-\frac{\ln3}{16}}}{4\cdot3^{\lceil4a\rceil}}
\right).\qedhere
\end{split}
\end{equation*}
\end{proof}

\subsection{Discussion}

Following our discussion in Section~\ref{sec:m-negative}, we now examine the implications of Theorem~\ref{theo:three-omm-bad-approximation} for the approximation ability of the \NSGA. For any constant $a>0$ and population size $4n+7\leq N\leq a|F^*|$, Theorem~\ref{theo:three-omm-bad-approximation} shows that, for any $t\geq 0$ and irrespective of $R_t$, the population $P_{t+1}$ obtained by either the original or the sequential survival selection of the \NSGA on the $3$-\OMM benchmark satisfies
\[
    \eps(P_{t+1})=\Omega\left(\min\left\{\sqrt{n},n\sqrt{\frac{\ln n}{N}}\right\}\right)
\]
with probability at least $1-\exp(-\Omega(n^{1-\ln 3/8}))$.

For population sizes $N=\omega(n)$ satisfying $N<|F^*|$, recalling from Theorem~\ref{theo:3-optimal-eps} that $\eps_{\mathrm{opt}}(N)=\Theta(n/\sqrt{N})$, we obtain, with the same probability,
\[
    \frac{\eps(P_{t+1})}{\eps_{\mathrm{opt}}(N)}=\Omega\left(\min\left\{\sqrt{\frac{N}{n}},\sqrt{\ln n}\right\}\right)=\omega(1).
\]
Hence, as for $m$-\OMM with even constant $m\geq 4$, the additive approximation error of the population obtained by the survival selection of the \NSGA is asymptotically larger than the best possible error for the same population size.

For $N=\Theta(|F^*|)$, we obtain $\eps(P_{t+1})=\Omega(\sqrt{\ln n})$ with high probability. Hence, even when the population size is an arbitrarily large constant multiple of the Pareto front size, the population obtained after survival selection fails to achieve even a constant additive approximation error with high probability. As in Section~\ref{sec:m-negative}, this result goes beyond the previously established coverage difficulties~\cite{ZhengD24many} by showing that some Pareto-optimal objective vectors cannot even be approximated with a constant additive error by the resulting population.

As in our analysis of $m$-\OMM with even constant $m\geq 4$, combining Lemma~\ref{lem:3-initialization} and Theorem~\ref{theo:three-omm-bad-approximation} with a union bound, we obtain that, when starting from a uniformly sampled initial population, the number of generations required by the \NSGA to obtain a population with an additive approximation error smaller than
\[
    \frac{1}{36}\min\left\{\sqrt{n},\sqrt{\frac{|F^*|\ln |F^*|}{N}}\right\}
\]
is lower bounded by $\exp(\Omega(n^{1-\ln 3/8}))$, both in expectation and with high probability.

Consequently, the approximation difficulties of the \NSGA established for even numbers of objectives $m\geq 4$ arise already for three objectives and cannot generally be overcome by employing sequential survival selection.

\section{Approximation Guarantees for the Sequential NSGA-II-T}

The previous two sections have revealed substantial approximation difficulties of the NSGA-II arising from its survival selection mechanism. A natural question is whether these difficulties can be overcome by changing only the way the crowding distance is computed. In this section, we show that this is indeed possible in a specific setting using the truthful crowding distance proposed in~\cite{ZhengGD26}. More precisely, we consider the sequential NSGA-II-T with fair parent selection and standard bitwise mutation without crossover optimizing the $m$-\OMM benchmark for any even constant $m\geq 4$. We prove that, when the population size is sufficiently close to but smaller than the size of the Pareto front, the sequential NSGA-II-T efficiently obtains and maintains approximations of asymptotically optimal quality.

\subsection{Properties of the Population and Survival Selection}

We first show that, starting from an arbitrary initial population, the sequential NSGA-II-T quickly obtains a population satisfying two properties that are important for our subsequent analysis: the population consists of $N$ individuals with distinct objective vectors and attains the maximum value of each objective. Moreover, both properties are maintained in all subsequent generations. Our analysis exploits two observations: no represented objective vector can be lost unless the resulting population already contains $N$ distinct objective vectors, and the maximum objective value attained by the population in each objective never decreases. These observations allow us to use multiplicative drift analysis to bound the time until both properties hold.

\begin{lemma}
\label{lem:mature-population}
     Let $m\ge 4$ be an even integer. 
     Consider the sequential NSGA-II-T with fair parent selection and standard bitwise mutation optimizing the $m$-\OMM problem with a population size $m<N\leq |F^*|$.
    For any constant $c_1>0$, let
    \[
        t_0=\lceil en(\ln n+\ln(N+m)+c_1\ln n)\rceil.
    \]
    Starting from an arbitrary initial population, with
    probability at least $1-n^{-c_1}$, the following two
    properties hold for all $t\geq t_0$.
    \begin{enumerate}
        \item $|f(P_t)|=N$.
        \item $\max_{x\in P_t}f_j(x)=2n/m$
              for all $j\in[m]$.
    \end{enumerate}
\end{lemma}

\begin{proof}
On $m$-\OMM, the combined population $R_t$ is a single
non-dominated front. In any intermediate population of survival
selection, each represented objective vector has exactly one
individual with positive truthful crowding distance, by
\cite[Lemma~1]{ZhengGD26}. Thus, while a duplicate objective
vector is present, the next removal deletes an individual of zero
truthful crowding distance and leaves all objective vectors represented.
When all objective vectors are distinct, they remain distinct
throughout the remaining removals. In particular,
\[
    |f(P_{t+1})|=\min\{N,|f(R_t)|\},
    \qquad
    f(P_{t+1})=f(R_t)\quad\text{if }|f(R_t)|\le N.
\]
For each objective $j\in[m]$, the first individual in its
sorting has infinite truthful crowding distance. There are at most
$m$ individuals with infinite distance at each step, so none
can be chosen for deletion while the intermediate population has
size greater than $N>m$. Hence
\[
    \max_{x\in P_{t+1}} f_j(x)=\max_{x\in R_t} f_j(x)
    \ge \max_{x\in P_t} f_j(x)
    \qquad(j\in[m]).
\]
These two observations prove that properties (i) and (ii) are
maintained once attained.

We now bound the time until both properties (i) and (ii)
hold for the first time. Let $T=\min\{t\ge0\mid |f(P_t)|=N\}$ and choose a set
$V\subseteq F^*$ of $N$ objective vectors. For $v\in V$ and
$j\in[m]$, consider the integer-valued potentials
\[
    X_t(v)=
    \begin{cases}
      \displaystyle\min_{x\in P_t}\sum_{i=1}^{m/2}|f_{2i}(x)-v_{2i}|,
        & t<T,\\
      0,&t\ge T,
    \end{cases}
    \qquad
    Y_t(j)=\frac{2n}{m}-\max_{x\in P_t}f_j(x).
\]
Both potentials are non-increasing and at most $n$. For $X_t(v)$,
this follows from $f(P_{t+1})=f(R_t)\supseteq f(P_t)$ when $t+1<T$,
and from $X_{t+1}(v)=0$ when $t+1\ge T$. For $Y_t(j)$, it follows
from the preservation of the maximum. If all $X_t(v)$ for $v\in V$
are zero, then $T\le t$, since otherwise $P_t$ would already represent
all $N$ vectors of $V$. All $Y_t(j)$ are zero exactly when property
(ii) holds at time $t$.

Condition on the history up to $P_t$ and suppose that $X_t(v)=d>0$.
In each block of an individual attaining the minimum in $X_t(v)$,
at least as many bits can be flipped toward the target block weight
as the absolute difference in that block. There are thus at least
$d$ choices of a single bit whose flip reduces the sum by one.
Under fair parent selection, the offspring of this individual
flips exactly one of these bits and no other with probability at least
\[
    \frac{d}{n}\left(1-\frac1n\right)^{n-1}\ge \frac{d}{en}.
\]
On this event, either $t+1\ge T$ and the potential is zero, or the
offspring's objective vector is represented in $P_{t+1}$ and the
potential decreases by at least one. For $Y_t(j)=d>0$, an individual
maximizing $f_j$ has exactly $d$ bits whose individual flip increases
$f_j$ by one. The same mutation probability applies, and preservation
of the maximum ensures a decrease by at least one.

For either potential $W_t$, let $T_W=\min\{t\geq0\mid W_t=0\}$. From the above arguments and the monotonicity of
$W_t$, for any $d>0$ with $\Pr[W_t=d]>0$, we have
\begin{equation*}
\begin{aligned}
    E[W_t-W_{t+1}\mid W_t=d]
    &\geq\Pr[W_t-W_{t+1}\geq1\mid W_t=d]\\
    &\geq\frac{d}{n}\left(1-\frac1n\right)^{n-1}
    \geq\frac{d}{en}.
\end{aligned}
\end{equation*}
Since $W_0\leq n$, the multiplicative drift theorem~\cite[Theorem~2.4.5]{Lengler20bookchapter} 
gives
\begin{equation*}
    \Pr[T_W>\lceil en(\ln n+r)\rceil]\leq e^{-r}
\end{equation*}
for all $r\geq0$.
Choosing $r=\ln(N+m)+c_1\ln n$, we obtain
\begin{equation*}
    \Pr[W_{t_0}>0]=\Pr[T_W>t_0]
    \leq\frac{n^{-c_1}}{N+m}.
\end{equation*}
Hence, by a union bound, the probability that at least one of properties (i) and (ii) fails to hold at generation $t_0$ is at most
\begin{equation*}
\begin{aligned}
    &\sum_{v\in V}\Pr[X_{t_0}(v)>0]
    +\sum_{j=1}^{m}\Pr[Y_{t_0}(j)>0]\leq(N+m)\frac{n^{-c_1}}{N+m}=n^{-c_1}.
\end{aligned}
\end{equation*}
Thus we proves the lemma.
\end{proof}

We now analyze the survival selection of the sequential NSGA-II-T, assuming that the parent population satisfies the two properties established in Lemma~\ref{lem:mature-population}.
We note that, by~\cite[Lemma~1]{ZhengGD26}, removing individuals with zero truthful crowding distance does not change the set of objective vectors represented in the
population and thus does not affect its additive approximation error.
Consequently, for our analysis of the approximation ability of the sequential NSGA-II-T, it suffices to consider the subsequent removals after all individuals with zero truthful crowding distance have been removed.

Recall that the sequential NSGA-II-T repeatedly removes an individual with minimum truthful crowding distance, breaking ties uniformly at random.
Hence, to bound from above the probability that a particular individual is removed, it is useful to determine the minimum truthful crowding distance and to bound from below the number of individuals attaining this minimum.
The key observation is that an individual whose objective vector has all its $m$ neighbors present in the population attains the smallest possible positive truthful crowding distance.
Since each missing objective vector is a neighbor of at most $m$ objective vectors, we can derive a lower bound on the number of such individuals via a simple counting argument.

\begin{lemma}
\label{lem:minimum-tCD}
     Let $m\ge 4$ be an even integer and let $n\geq 2m^2$.
    Consider the sequential NSGA-II-T optimizing the
    $m$-\textsc{OneMinMax} problem with a population
    size $N=|F^*|-k$, where $0\leq k\leq \frac{|F^*|}{4(m+1)}$.
    Assume that $P_t$ satisfies properties (i) and (ii)
    in Lemma~\ref{lem:mature-population}.
    Let $R_t'$ be an arbitrary intermediate population
    during survival selection after all individuals
    with zero $\mathrm{tCD}$ have been removed.
    Then the following properties hold.
    \begin{enumerate}
        \item For each $x\in R_t'$, $\mathrm{tCD}(x)\ge \frac{m^2}{n}$.
        \item $\left|\left\{x\in R_t'\mid \mathrm{tCD}(x)=\frac {m^2}{n}\right\}\right|\ge \frac {|F^*|}2.$
        \item For $x\in R'_t$ with
        $\mathrm{tCD}(x)=\frac {m^2}{n}$, at least one neighbor
        of $f(x)$ is contained in $f(R_t')$.
    \end{enumerate}
\end{lemma}

\begin{proof}
Since $|f(R_t)|\geq |f(P_t)|=N$ by our assumption, from~\cite[Lemma~1]{ZhengGD26}, we know that after all individuals with zero truthful crowding distance have been removed, exactly one representative of
each objective vector in $f(R_t)$ remains.
Hence, every subsequent intermediate population contains at least $N$ individuals with pairwise distinct objective vectors.
In each objective, the maximum in $R_t$ equals $2n/m$ by
property (ii) of Lemma~\ref{lem:mature-population}, and the minimum
equals zero because the paired objective also attains $2n/m$. Noting that \[
\begin{aligned}
N&=|F^*|-k\geq\left(1-\frac1{4(m+1)}\right)|F^*|\geq\frac34\left(1+\frac{2n}{m}\right)^{m/2}\geq\frac34(1+n)>m, 
\end{aligned}
\]
where the first inequality follows from $k\leq |F^*|/(4(m+1))$, the second uses $1-1/(4(m+1))\geq 3/4$ as $m\ge 2$ and $|F^*|=(1+2n/m)^{m/2}$, the third follows from Bernoulli's inequality, and the last inequality holds since $n\geq 2m^2$, we have $f_i^{\max}=2n/m$ and $f_i^{\min}=0$ for all $i\in[m]$ throughout survival selection as in the proof of Lemma~\ref{lem:mature-population}.

For distinct individuals $x,y$ in $R'_t$, their normalized distance is
\[
    d(x,y)=\frac{m}{2n}\sum_{j=1}^m|f_j(x)-f_j(y)|
    =\frac{m}{n}\sum_{j=1}^{m/2}|f_{2j}(x)-f_{2j}(y)|
    \ge\frac mn.
\]
The equality of the two expressions uses
$f_{2j-1}(x)+f_{2j}(x)=2n/m$, and the lower bound is attained
exactly when $f(x)$ and $f(y)$ are neighbors. Each of the $m$
contributions to $\mathrm{tCD}(x)$ is at least $m/n$,
with an empty predecessor set contributing $\infty$. This proves
(i). Equality in (i) requires a predecessor at distance $m/n$
in every sorting, which also proves (iii).

To prove (ii), consider an objective vector whose even-indexed
coordinates are all in $[1..2n/m-1]$. If it and all its $m$
neighbors are present, then for each objective $i$ its neighbor
with $f_i$ increased by one precedes it in the sorting by $f_i$.
Thus, all $m$ contributions equal $m/n$, independently of how
ties in objective values are broken.
There are $(2n/m-1)^{m/2}$ objective vectors in this interior
range. At most $k$ objective vectors are missing from $f(R'_t)$,
and each missing vector rules out at most $m$ interior neighbors
from the preceding argument. Hence at least
\begin{align*}
    \left(\frac{2n}{m}-1\right)^{m/2}&-(m+1)k
    = |F^*|\left(1-\frac{2m}{2n+m}\right)^{m/2}-(m+1)k\\
    &\ge |F^*|\left(1-\frac{m^2}{2n+m}\right)-(m+1)k\ge \frac{|F^*|}{2}
\end{align*}
individuals attain $\mathrm{tCD}=m^2/n$, where the first inequality
uses Bernoulli's inequality, and the second uses $n\ge 2m^2$ and $(m+1)k\le |F^*|/4$.
\end{proof}

Lemma~\ref{lem:minimum-tCD} allows us to bound the probability that a particular objective vector is removed in a single removal step.
In the following lemma, we extend this result to bound the probability that all objective vectors in a given set $S\subseteq f(R_t)$ are lost during survival selection.

The key observation is that, after all individuals with zero truthful crowding distance have been removed, the probability of removing any particular objective vector
in each subsequent removal step is at most $2/|F^*|$, irrespective of the previous removals.
This allows us to bound the probability that the objective vectors in $S$ are removed in a given order at given removal steps.
Since at most $k$ such removal steps are performed, a union bound over all possible choices of these steps and orders gives the desired result.

\begin{lemma}
\label{lem:joint-deletion}
     Let $m\ge 4$ be an even integer and let $n\geq 2m^2$. 
    Consider the sequential NSGA-II-T optimizing the $m$-\textsc{OneMinMax} problem with a population size $N=|F^*|-k$, where $0\leq k\leq \frac{|F^*|}{4(m+1)}$. Assume that $P_t$ satisfies (i) and (ii) in Lemma~\ref{lem:mature-population}. For any $S\subseteq f(R_t)$ with $|S|=s$, we have
    \[
        \Pr[S\cap f(P_{t+1})=\emptyset\mid R_t]
        \le \left(\frac{2k}{|F^*|}\right)^s.
    \]
\end{lemma}

\begin{proof}
Condition on $R_t$. Removing individuals with zero truthful
crowding distance preserves every objective vector, and all subsequent
removals delete distinct objective vectors. There are exactly
$q=|f(R_t)|-N\le k$ such steps. By
Lemma~\ref{lem:minimum-tCD}(i)--(ii), immediately before each
of these steps the minimum truthful crowding distance is $m^2/n$
and at least $|F^*|/2$ individuals attain it. Conditional on the
entire state and history before a step, uniform tie-breaking
therefore gives probability at most $2/|F^*|$ of removing any
specified objective vector.

The case $S=\emptyset$ holds with the right-hand side interpreted
as one. If $s>q$, the event is impossible. Otherwise, fix
$s$ increasing removal indices among $[1..q]$ and an ordering of
the $s$ vectors in $S$. At each specified step the events at all
earlier specified steps are determined by its preceding history.
Successive conditional expectations thus bound the probability
of the prescribed removals by $(2/|F^*|)^s$.
Taking the union over the sets of indices and orders gives
\[
    \Pr[S\cap f(P_{t+1})=\emptyset\mid R_t]
    \le \binom{q}{s}s!\left(\frac{2}{|F^*|}\right)^s
    \le \left(\frac{2k}{|F^*|}\right)^s. \qedhere
\]
\end{proof}

\subsection{An Upper Bound on the Additive Approximation Error}

We now turn to the analysis of the approximation quality
of the populations obtained by the sequential NSGA-II-T.
From Lemma~\ref{lem:m-eps-error}, we have
\begin{equation}
\begin{aligned}
    \eps(P_t)
    &=\max_{v\in F^*}\min_{x\in P_t}
    \max_{j\in[m/2]}|f_{2j}(x)-v_{2j}|\leq\max_{v\in F^*}\min_{x\in P_t}
    \sum_{j=1}^{m/2}|f_{2j}(x)-v_{2j}|.
\end{aligned}
\label{eq:eps-distance}
\end{equation}
Hence, to bound $\eps(P_t)$ from above, it suffices to
bound
\[
    D_t(v):=\min_{x\in P_t}\sum_{j=1}^{m/2}|f_{2j}(x)-v_{2j}|
\]
from above for all $v\in F^*$.

To analyze how $D_t(v)$ changes in one generation, we
further define
\[
    D_t'(v)=\min_{x\in R_t}
    \sum_{j=1}^{m/2}|f_{2j}(x)-v_{2j}|.
\]
Note that
\begin{equation}
    D_{t+1}(v)-D_t(v)
    =\underbrace{D_{t+1}(v)-D_t'(v)}_
    {\text{loss due to survival selection}}
    -\underbrace{(D_t(v)-D_t'(v))}_
    {\text{progress due to offspring generation}}.
    \label{eq:distance-change}
\end{equation}
We analyze the two terms on the right-hand side
of~\eqref{eq:distance-change} separately.
We first consider the loss due to survival selection.
The key observation is that, by property (iii) in
Lemma~\ref{lem:minimum-tCD}, whenever an objective vector
is removed, at least one of its neighbors is still present
in the population.
Consequently, for $D_{t+1}(v)-D_t'(v)\geq s$ to hold,
a sequence of $s$ distinct objective vectors starting
with an objective vector closest to $v$ in $f(R_t)$
and with any two consecutive objective vectors being
neighbors has to be removed during survival selection.
Lemma~\ref{lem:joint-deletion} together with a union
bound over all such sequences gives the following result.

\begin{lemma}\label{lem:distance-increase}
    Let $m\ge 4$ be an even integer and let $n\geq 2m^2$.   
    Consider the sequential NSGA-II-T optimizing the $m$-\textsc{OneMinMax} problem with a population size $N=|F^*|-k$, where
    $0\leq k\leq \frac{|F^*|}{4(m+1)}$.
    Assume that $P_t$ satisfies properties (i) and
    (ii) in Lemma~\ref{lem:mature-population}. For any $v\in F^*$ and any integer $s\ge 1$, we have
    \[
        \Pr[D_{t+1}(v)-D_t'(v)\ge s\mid R_t]
        \le \left(\frac{2mk}{|F^*|}\right)^s.
    \]
\end{lemma}

\begin{proof}
Condition on $R_t$ and deterministically choose a vector
$u_0\in f(R_t)$ at minimum distance $D'_t(v)$ from $v$, measured
by the sum of the absolute differences in the even-indexed coordinates.
Suppose that $D_{t+1}(v)-D'_t(v)\ge s$. Every vector at distance
less than $D'_t(v)+s$ from $v$ is absent from $f(P_{t+1})$.
In particular, $u_0$ must be deleted during survival selection.

For $i\in[0..s-2]$, suppose that we have found a path of neighbors
$u_0,\ldots,u_i$ that are deleted in this order. The deletion of
$u_i$ occurs after the duplicate removals and is at truthful
crowding distance $m^2/n$. By Lemma~\ref{lem:minimum-tCD}(iii),
at least one neighbor $u_{i+1}$ of $u_i$ is still present at that
step. It is distinct from all earlier path vertices because they
were already deleted. Each edge adds at most one to the distance
from $v$, hence $u_{i+1}$ is at distance at most
$D'_t(v)+i+1\le D'_t(v)+s-1$. It must therefore be deleted later.
This proves the existence of a path of $s$ distinct deleted
vertices starting at $u_0$.

There are at most $m^{s-1}$ such paths in $f(R_t)$ because
each vector has at most $m$ neighbors. Applying
Lemma~\ref{lem:joint-deletion} to the set of vertices of each
path and taking a union bound gives
\[
    \Pr[D_{t+1}(v)-D'_t(v)\ge s\mid R_t]
    \le m^{s-1}\left(\frac{2k}{|F^*|}\right)^s
    \le \left(\frac{2mk}{|F^*|}\right)^s. \qedhere
\]
\end{proof}

We now take into account the progress due to offspring generation in~\eqref{eq:distance-change}.
One might be tempted to directly apply multiplicative drift analysis to $D_t(v)$ to bound the first time it reaches or falls below a given threshold.
However, since $D_t(v)$ may increase again due to survival selection, such a bound does not suffice for our purpose.
Recall that we aim to show that the sequential
NSGA-II-T obtains and maintains a good approximation
of the Pareto front for a polynomial number of generations.
Consequently, we need to bound $D_t(v)$ at any given
sufficiently late generation.

To overcome this difficulty, we introduce a non-increasing
auxiliary process that accounts only for the progress
due to offspring generation.
Using multiplicative drift analysis, we show that,
with high probability, the auxiliary process reaches
zero within $O(n\log n)$ generations and remains at
zero thereafter.
It remains to ensure that the cumulative loss due to
survival selection, which is ignored by the auxiliary
process, is not too large.
Using Lemma~\ref{lem:distance-increase}, we show that
this loss over the same period is bounded by a constant
with high probability.
Together, these two results give the following lemma.

\begin{lemma}\label{lem:constant-distance}
    Let $m\ge 4$ be an even integer, $c_2>0$, $\delta>0$ and $n\ge\max\left\{2m^2,\left(\frac{8m(c_2+3)}{\delta}\right)^{4/\delta}\right\}$. 
     Consider the sequential NSGA-II-T with fair parent selection and standard bitwise mutation optimizing the $m$-\OMM problem with a population size $N=|F^*|-k$, where $1\leq k\leq |F^*|/n^{1+\delta}$.
    Let $t_0\ge0$ be an integer and let $t_1=\lceil en(c_2+2)\ln n\rceil$. Fix an arbitrary population $P_{t_0}$ satisfying properties (i) and (ii) in Lemma~\ref{lem:mature-population}. Then for any
    $t\ge t_0+t_1$ and any $v\in F^*$,
    \[
        \Pr\left[D_t(v)\ge \left\lceil\frac{2(c_2+1)}{\delta}\right\rceil\right]\le n^{-c_2}.
    \]
\end{lemma}

\begin{proof}
Let $v\in F^*$ and let $t'\ge t_0$ be the start of an interval
of $t_1$ generations. Let $C=\lceil 2(c_2+1)/\delta\rceil$.
For $j\ge t'$, let $\mathcal F_j$ consist of the algorithm's
history through the construction of $P_j$, before generating
offspring in generation $j$. For each $j\ge t'$, define
\[
    X_j=D_{j+1}(v)-D'_j(v),\quad
    S_j=\sum_{i=t'}^{j-1}X_i,\quad
    Z_j=\max\{0,D_j(v)-S_j\}.
\]
Here $X_j\ge0$ because $P_{j+1}$ is contained in $R_j$, and
$S_{t'}=0$. Since $D'_j(v)\le D_j(v)$, we have
\[
    Z_{j+1}=\max\{0,D'_j(v)-S_j\}
    \le\max\{0,D_j(v)-S_j\}=Z_j.
\]
If $Z_j>0$, then $Z_j$ is at least one and $D_j(v)\ge Z_j$.
In this state, decreasing the distance by at least one during
offspring generation decreases $Z_j$ by at least one.
The offspring of a closest parent has at least $D_j(v)$
single-bit flips that move its block weights one step toward $v$,
as in the proof of Lemma~\ref{lem:mature-population}. Since fair
parent selection mutates this parent once, the conditional
probability of such a flip and no other is at least
$D_j(v)/(en)$. It follows that
\[
    E[Z_j-Z_{j+1}\mid\mathcal F_j]\ge \frac{Z_j}{en},
\]
Let $T=\min\{j\geq t'\mid Z_j=0\}$.
Since $Z_{t'}=D_{t'}(v)\leq n$, the multiplicative
drift theorem~\cite[Theorem~2.4.5]{Lengler20bookchapter}
gives 
\begin{equation*}
    \Pr[T-t'>\lceil en(\ln n+r)\rceil]\leq e^{-r}
\end{equation*}
for all $r\geq0$. 
Choosing $r=(c_2+1)\ln n$, we obtain
\begin{equation*}
    \Pr[Z_{t'+t_1}>0]
    =\Pr[T-t'>t_1]
    \leq n^{-(c_2+1)}.
    \label{eq:auxiliary-process-bound}
\end{equation*}

Next, properties (i) and (ii) of Lemma~\ref{lem:mature-population}
hold throughout the interval by their preservation. Since
$n^{1+\delta}\ge n\ge 2m^2\ge4(m+1)$ as $m\ge4$, we have
$k\le |F^*|/(4(m+1))$. For each $j\in[t'..t'+t_1-1]$ and integer
$a\ge 1$, Lemma~\ref{lem:distance-increase} gives
\[
    \Pr[X_j\ge a\mid\mathcal F_j,R_j]
    \le \left(\frac{2mk}{|F^*|}\right)^a
    \le \left(\frac{2m}{n^{1+\delta}}\right)^a.
\]
The bound applies given $\mathcal F_j,R_j$ because it holds
for each realized combined population and the subsequent
deletion choices use uniform tie-breaking conditional on
the current state. It applies given $\mathcal F_j$ by averaging.

If $S_{t'+t_1}\ge C$, then there exist nonnegative integers
$a_j\le X_j$ for $j\in[t'..t'+t_1-1]$ with $\sum_j a_j=C$.
For a fixed such tuple of thresholds, successive conditioning
on $\mathcal F_j$ bounds the probability that $X_j\ge a_j$
for every $j$ by $(2m/n^{1+\delta})^C$. There are
$\binom{t_1+C-1}{C}\le t_1^C$ tuples, since each can be encoded
by a nondecreasing list of $C$ indices from the interval.
Therefore
\begin{align*}
    \Pr[S_{t'+t_1}\ge C]
    &\le \left(\frac{2mt_1}{n^{1+\delta}}\right)^C
      \le \left(\frac{2em(c_2+3)\ln n}{n^\delta}\right)^C\\
    &\le \left(\frac{8m(c_2+3)}{\delta}n^{-3\delta/4}\right)^C
      \le n^{-\delta C/2}\le n^{-(c_2+1)}.
\end{align*}
where the second inequality uses $t_1\le en(c_2+3)\ln n$, 
the third follows from $ex\le e^x$ for $x=(\delta/4)\ln n$, and the fourth uses $n\ge\left(\frac{8m(c_2+3)}{\delta}\right)^{4/\delta} $.

If $Z_{t'+t_1}=0$ and $S_{t'+t_1}<C$, then
$D_{t'+t_1}(v)\le S_{t'+t_1}<C$. The two probability bounds
above therefore give
$\Pr[D_{t'+t_1}(v)\ge C]\le 2n^{-(c_2+1)}\le n^{-c_2}$.
Since the starting time $t'\ge t_0$ was arbitrary, this proves
the lemma.
\end{proof}

We are now ready to prove the main result of this section.
Recall that $\eps(P_t)\leq\max_{v\in F^*}D_t(v)$.
Hence, it suffices to bound $D_t(v)$ simultaneously for all $v\in F^*$ and all generations in the considered time interval.
With a suitable choice of parameters in Lemmas~\ref{lem:mature-population}
and~\ref{lem:constant-distance} and a union bound over all objective vectors on the Pareto front and all generations in this interval, we obtain the following
theorem.

\begin{theorem}\label{theo:NSGA-II-T-approximation}
    Let $m\geq4$ be an even integer, let $c,p>0$ be constants,
    and let $0<\delta<m/2-1$. Let $n$ be divisible by $m/2$ and satisfy
    \[
        n\ge\max\left\{2m^2,
        \left(\frac{8m(c+p+m/2+5)}{\delta}\right)^{4/\delta}
        \right\}.
    \]
    Consider the sequential NSGA-II-T with fair parent selection and standard bitwise mutation optimizing the $m$-\OMM problem with a population size $N=|F^*|-k$, where $1\leq k\leq |F^*|/n^{1+\delta}$.
    Let
    \begin{align*}
        t_0&=\left\lceil en\left(
        \ln(N+m)+(c+p+m/2+3)\ln n\right)\right\rceil,\\
        t_1&=\lceil en(c+p+m/2+4)\ln n\rceil.
    \end{align*}
    Starting from an arbitrary initial population,
    with probability at least $1-n^{-c}$,
    for all $t\in[t_0+t_1..t_0+t_1+\lfloor n^p\rfloor]$,
    we have
    \[
        1\le\eps(P_t)<
        \left\lceil\frac{2c+2p+m+6}{\delta}\right\rceil.
    \]
\end{theorem}

\begin{proof}
Let $c_1=c_2=c+p+m/2+2$ and $C=\lceil 2(c_2+1)/\delta\rceil$.
Applying Lemma~\ref{lem:mature-population} with
$c_1=c+p+m/2+2$ gives the stated $t_0$.
Let $A$ be the event that
$P_{t_0}$ has $N$ distinct objective vectors and attains
$2n/m$ in all objectives. Then Lemma~\ref{lem:mature-population} gives
$\Pr[A^c]\le n^{-c_1}$.

For each population satisfying $A$, we can start the analysis of
Lemma~\ref{lem:constant-distance} from that population at time $t_0$.
With $c_2=c+p+m/2+2$, the lemma requires
$n\ge\max\{2m^2,(8m(c_2+3)/\delta)^{4/\delta}\}$, which holds
by the hypothesis, and its interval length is the stated $t_1$.
The bound is uniform over all these starting populations, so
\[
    \Pr[D_t(v)\ge C\mid A]\le n^{-c_2}
    \qquad(t\ge t_0+t_1,\ v\in F^*).
\]
Let $I=[t_0+t_1..t_0+t_1+\lfloor n^p\rfloor]$.
Using $\eps(P_t)\le\max_{v\in F^*}D_t(v)$ from
\eqref{eq:eps-distance} and taking a union bound over $I$ and $F^*$,
we obtain
\begin{align*}
    \Pr[\exists t\in I, \eps(P_t)\ge C]
    &\le \Pr[A^c]+\sum_{t\in I}\sum_{v\in F^*}
        \Pr[D_t(v)\ge C\mid A]\\
    &\le n^{-c_1}+(\lfloor n^p\rfloor+1)|F^*|n^{-c_2}\\
    &\le n^{-(c+p+m/2+2)}+2n^{-(c+2)}
    \le n^{-c},
\end{align*}
where $|F^*|=(2n/m+1)^{m/2}\le n^{m/2}$ since $m\ge4$
and $n\ge2$. Finally, $N<|F^*|$ leaves at least one Pareto
front point unrepresented in each generation. Since the objective
values are integers, Lemma~\ref{lem:approximation-error} gives
$\eps(P_t)\ge1$ for all $t$. Substituting $c_2=c+p+m/2+2$
into $C$ proves the claim.
\end{proof}

\subsection{Discussion}

Theorem~\ref{theo:NSGA-II-T-approximation} shows that, for any even constant $m\geq 4$ and any constant $0<\delta<m/2-1$, the sequential NSGA-II-T optimizing the $m$-\OMM benchmark with a population size $N=|F^*|-k$ satisfying $1\leq k\leq |F^*|/n^{1+\delta}$ obtains a population with an additive approximation error of $O(1)$ within $O(n\log n)$ generations and maintains an error of $O(1)$ for any fixed polynomial number of subsequent generations, with high probability. We note that this result holds even when starting from an arbitrary initial population. Since Theorem~\ref{theo:optimal-eps} gives $\eps_{\mathrm{opt}}(N)=\Theta(1)$ for these population sizes, the bound on the additive approximation error is asymptotically tight.

It is particularly interesting to compare this result with our negative results for the \NSGA with the original crowding distance. For the same population sizes, Theorem~\ref{theo:m-bad-approximation} shows that, irrespective of whether the original or the sequential survival selection is employed, the population obtained after survival selection has an additive approximation error of $\Omega((\ln n)^{2/m})$ with high probability. As shown in Section~\ref{sec:m-negative}, when starting from a uniformly sampled initial population, the \NSGA requires $\exp(\Omega(n^{1-\ln 3/8}))$ generations to achieve even a constant additive approximation error, both in expectation and with high probability. Hence, for these population sizes, replacing the original crowding distance with the truthful crowding distance reduces the time required by the sequential \NSGA to obtain a constant additive approximation error from superpolynomial to $O(n\log n)$ generations with high probability. This shows that the approximation difficulties established in Section~\ref{sec:m-negative} can be overcome, at least in this setting, solely by changing the way the crowding distance is computed.

We note, however, that our approximation guarantee is restricted to population sizes very close to the size of the Pareto front. It remains open whether the sequential NSGA-II-T can efficiently obtain and maintain approximations of asymptotically optimal quality for a substantially wider range of population sizes. In particular, an interesting question is whether this is possible when the population size is a fixed fraction of the Pareto front size.

\section{Conclusion}
\label{sec:con}

This work presents the first theoretical analysis of the approximation ability of the NSGA-II beyond two objectives. Our results show that the difficulties of the NSGA-II are not limited to covering entire Pareto fronts but persist even when only good approximations are sought. To quantify these difficulties, we determined the exact optimal additive approximation error $\eps_{\mathrm{opt}}(N)$ for a class of multi-objective optimization problems sharing the same Pareto front as the $m$-\OMM benchmark with an even number of objectives.

Already on the simple $m$-\OMM benchmark with any even constant $m\geq 4$, we showed that, for any population size $N=\omega(n)$ satisfying $N<|F^*|$, the population $P$ obtained by either the original or the sequential survival selection of the NSGA-II satisfies $\eps(P)/\eps_{\mathrm{opt}}(N)=\omega(1)$ with high probability, irrespective of the combined parent and offspring population. For $|F^*|\leq N\leq a|F^*|$ with an arbitrary constant $a\geq 1$, we showed that $\eps(P)=\Omega((\ln n)^{2/m})$ with high probability. Hence, even when the population size is an arbitrarily large constant multiple of the size of the Pareto front, the NSGA-II fails to efficiently obtain a population with a constant additive approximation error. These results provide a finer characterization of the difficulties of the NSGA-II than the previously established coverage results~\cite{ZhengD24many}, revealing that the populations obtained by the NSGA-II can also be poorly distributed across the Pareto front. By conducting a similar analysis for the $3$-\OMM benchmark, we further showed that these approximation difficulties arise already for three objectives.

On the positive side, we showed that these difficulties can be overcome in a specific setting by replacing the original crowding distance with the truthful crowding distance proposed in~\cite{ZhengGD26}. When the population size is sufficiently close to but smaller than the size of the Pareto front, the sequential NSGA-II-T obtains an approximation of asymptotically optimal quality within $O(n\log n)$ generations and maintains such an approximation quality for any fixed polynomial number of subsequent generations, with high probability. A natural direction for future research is to determine for which smaller population sizes the sequential NSGA-II-T can still efficiently compute approximations of asymptotically optimal quality.

\subsection*{Acknowledgments}
This work was supported by Guangdong Basic and Applied Basic Research Foundation (Grant No. 2025A1515011936), National Natural Science Foundation of China (Grant No. 62306086), and Xinjiang Tianshan Innovative Research Team (2025D14009). 
This research benefited from the support of the FMJH Program PGMO. We thank Ruizhe Yao for his participation in the initial derivation of the optimal additive approximation error for the three-objective \OMM benchmark.

\bibliographystyle{alpha}
\bibliography{ich_master,alles_ea_master,rest}

\end{document}